%% file: acl_latex.tex
\documentclass[11pt]{article}

\usepackage{silence}
\PassOptionsToPackage{dvipsnames,table}{xcolor}
\usepackage[final]{acl}

\usepackage{times}
\usepackage{latexsym}
\usepackage{amsmath}
\usepackage{amssymb}

\usepackage[T1]{fontenc}

\usepackage[utf8]{inputenc}

\usepackage{microtype}
\usepackage{xcolor}

\usepackage{inconsolata}

\usepackage{graphicx}
\usepackage{booktabs}
\usepackage{algorithm}
\usepackage{algpseudocode}
\usepackage{fontawesome5}

\definecolor{LakersPurple}{HTML}{552583}
\definecolor{LakersGold}{HTML}{FDA888}
\definecolor{lightyellow}{RGB}{255,249,207}
\definecolor{ModuleGreen}{HTML}{256C25}

\newcommand{\twolinegain}[2]{%
  \begin{tabular}[c]{@{}c@{}}%
  #1\\[-0.35ex]
  {\scriptsize\textcolor{red}{#2}}%
  \end{tabular}%
}

\newcommand{\save}[2]{#1{\scriptsize\textcolor{red}{$_{-#2\%}$}}}
\newcommand{\clawname}{
  \textbf{
    \textcolor{LakersPurple}{0\kern-0.2em}
    \textcolor{LakersGold}{x\kern-0.2em}
    \textcolor{LakersPurple}{C\kern-0.2em}
    \textcolor{LakersPurple}{l\kern-0.2em}
    \textcolor{LakersGold}{a\kern-0.2em}
    \textcolor{LakersPurple}{w\kern-0.2em}
    \textcolor{Black}{:}
  }
}

\newcommand{\claw}{
  \protect\raisebox{-0.8ex}{\includegraphics[height=4.8ex]{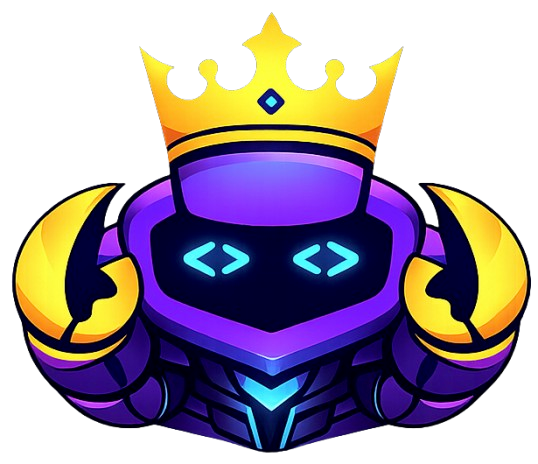}}\hspace{-0.7em}
  \clawname\hspace{-0.8em}
  Autonomous Open-ended Agents with Phase-aware Budget Allocation and Temporal Pressure
}

\title{\claw}

\author{
 \textbf{Yu Zhou\textsuperscript{1*}},
 \textbf{Xinyuan Dou\textsuperscript{1*}},
 \textbf{Yudong Cao\textsuperscript{2}},
 \textbf{Junhao Song\textsuperscript{1$\dagger$}}
\\
\\
 \textsuperscript{1}Imperial College London,
 \textsuperscript{2}Zapata Quantum
\\
 \small{
   \textbf{* Equal contribution.} \
   \textbf{$\dagger$ Project lead:} \href{mailto:junhao.song23@imperial.ac.uk}{junhao.song23@imperial.ac.uk}
 } \\
 \small{
 \textcolor{Goldenrod}{\faTrophy} \textbf{\textcolor{yellow!15!orange}{Hackathon Champion:}} \href{https://0xclaw-ai.github.io/}{0xclaw-ai.github.io}
 } \
 \small{
   \faGithub \ \href{https://github.com/0xclaw-ai/0xClaw}{0xclaw-ai/0xClaw} \
   \raisebox{-1ex}{\includegraphics[height=3.8ex]{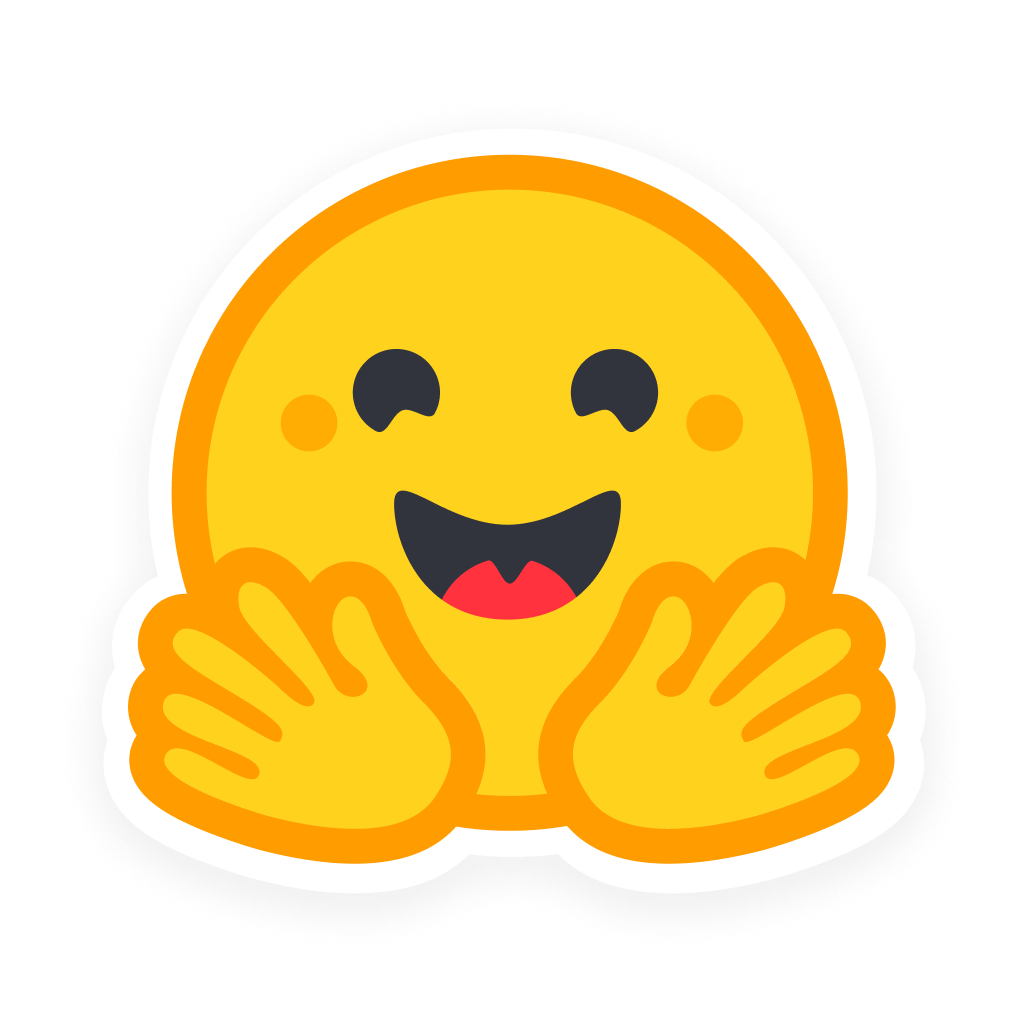}}\href{https://huggingface.co/0xclaw-ai/budgetrouter-qwen3.5-2b-lora}{0xclaw-ai/budgetrouter-qwen3.5-2b-lora}
 }
}

\begin{document}

\twocolumn[{
\renewcommand\twocolumn[1][]{#1}
\maketitle
\begin{center}
    \captionsetup{type=figure}
    \centering
    \includegraphics[width=\linewidth]{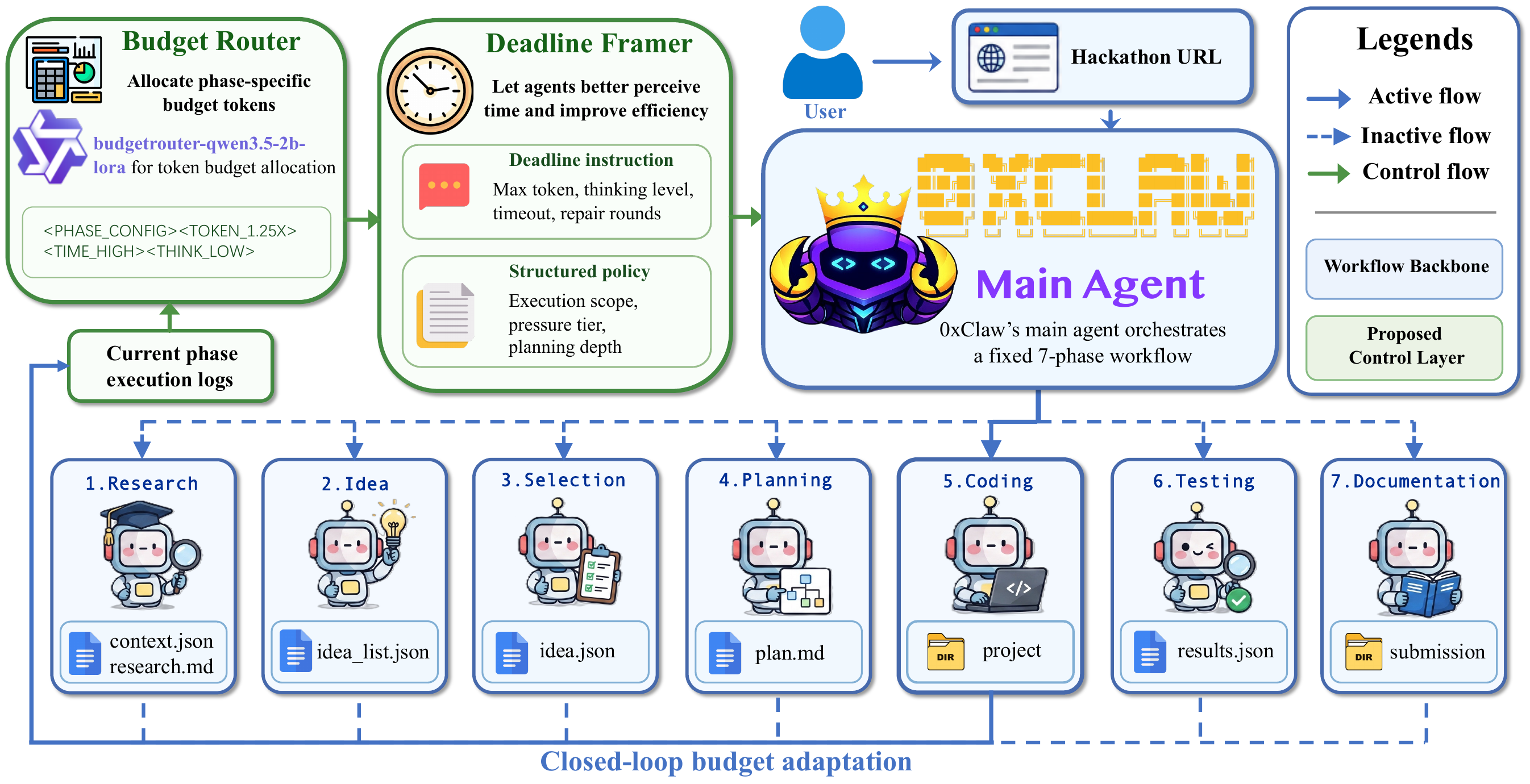}
    \caption{\textbf{Phase-aware budget control pipeline.} \textbf{\textcolor{LakersPurple}{0\kern-0.2em}
    \textcolor{LakersGold}{x\kern-0.2em}
    \textcolor{LakersPurple}{C\kern-0.2em}
    \textcolor{LakersPurple}{l\kern-0.2em}
    \textcolor{LakersGold}{a\kern-0.2em}
    \textcolor{LakersPurple}{w}} runs a hackathon as seven phases, from research to documentation. The \textcolor{ModuleGreen}{\textbf{Budget Router}} reads the workspace state and predicts a control token for each phase. The \textcolor{ModuleGreen}{\textbf{Deadline Framer}} combines the token with cumulative spend into a deadline instruction, injected at the boundary.}
    \label{fig:teaser}
\end{center}
}]

\begin{abstract}
Large language model agents handle structured coding tasks well, but open-ended projects are harder. A hackathon gives an agent an open goal, a hard deadline and several artifacts to deliver. The agent has to decide how to split its budget across phases and when to stop widening scope. Most agents do neither. 0xClaw is a multi-agent framework that splits a hackathon run into seven phases. Each phase hands a typed artifact to the next. The Budget Router is a small fine-tuned Qwen3.5-2B model. It reads the workspace state and predicts a per-phase control token for token budget, time, reasoning effort and repair rounds. The Deadline Framer turns each token, together with the cumulative execution log, into a plain deadline instruction given to the agent at the start of each phase. Our study covers 20 hackathon tasks, 10 baselines and more than 200 agent runs. 0xClaw matches Claude Code at the best pass@1 (1.00) and exceeds ARIS (0.95), the two strongest baselines. Against Claude Code, it achieves comparable quality and pass@1 while using 59\% fewer tokens. The trade-off is wall-clock time, about 2.5 times that of ARIS.
\end{abstract}

\input{1_intro}
\input{2_relatework} 
\input{3_task} 
\input{4_method} 
\input{5_experiment} 
\input{6_conclusion} 
\input{7_limitation}
\input{8_ethical}
\input{9_acknowledgments}

\bibliography{ref}

\input{appendix}

\end{document}

%% file: 1_intro.tex
\section{Introduction}
\label{sec:intro}

\begin{figure*}[t]
    \centering
    \includegraphics[width=\linewidth]{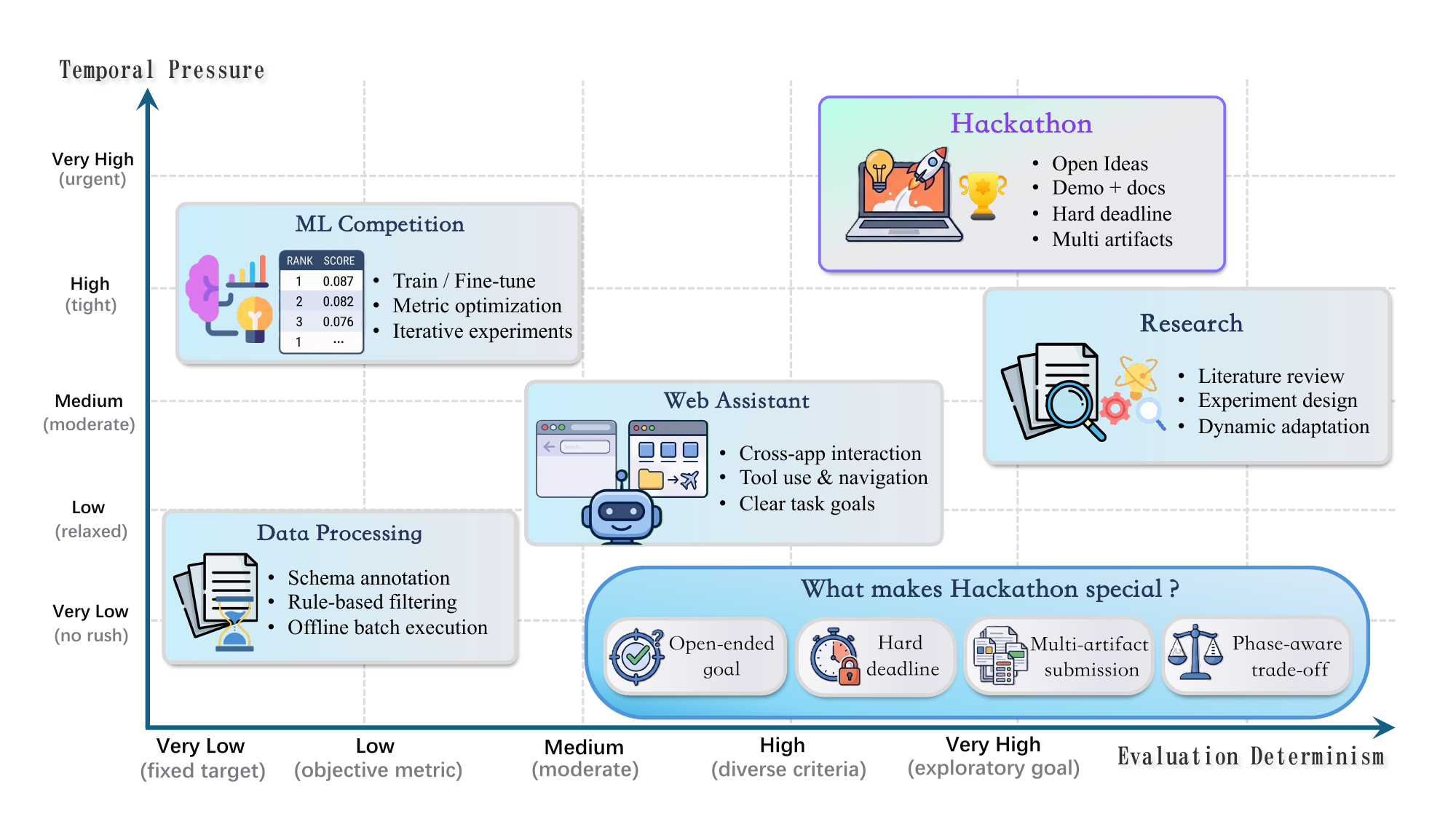}
    \caption{\textbf{Hackathon tasks in the landscape of agent settings.} Five settings on two axes: evaluation determinism and temporal pressure. Hackathons sit at the high-pressure, open-criteria corner and combine open goals, hard deadlines, multi-artifact submissions, and phase-aware trade-offs. No other setting combines all four.}
    \label{fig:task_landscape}
\end{figure*}

Large language models (LLMs) now run entire projects, not just single steps. Recent agent frameworks carry a task from start to finish, across research \cite{lu2024aiscientistfullyautomated, yamada2025aiscientistv2workshoplevelautomated}, software development \cite{jiang2025aideaidrivenexplorationspace, NEURIPS2024_5a7c9475}, and multi-agent task decomposition \cite{baek-etal-2025-researchagent, zhang2025aflowautomatingagenticworkflow, yue-etal-2025-masrouter}. A hackathon is a hard case of this setting \cite{falk2025hackathons, ege2024and}. Figure \ref{fig:task_landscape} positions hackathons against four adjacent agent settings. Only hackathons combine open goals, hard deadlines, multiple artifacts, and phase-aware scope trade-offs. The agent has to spread a limited budget across phases and stop widening scope as the deadline nears. Most agents control neither. They have no way to plan spending across phases and no way to turn the deadline into a change in behavior.

Prior work mostly improves how tasks are split and assigned. Multi-agent systems build roles and execution graphs \cite{qian2024chatdev, zhang2025multiagentarchitecturesearchagentic, yue-etal-2025-masrouter}. Budget-aware methods cap tokens or tool calls for one response or reasoning trace \cite{han-etal-2025-token, li2026selfbudgeteradaptivetokenallocation, liu2025budgetawaretooluseenableseffective}. Neither line plans a budget across the phases of a whole project. Neither turns a deadline into per-phase behavior.

A phase-aware agent is hard to build for three reasons. \textbf{(i)} Long context: the agent carries requirements, ideas, failed attempts and test results in one growing window. Recall drops as it grows \cite{liu2024lost, li2026escapingcontextbottleneckactive}. \textbf{(ii)} Local budget: existing methods are bound to one call at a time and do not plan spending across phases \cite{han-etal-2025-token, liu2025budgetawaretooluseenableseffective}. \textbf{(iii)} No time sense: agents need an external deadline signal \cite{sehgal2026realtimedeadlinesrevealtemporal}, but converting it into phase-specific instructions remains unstudied.

We present \textbf{0xClaw}, a multi-agent framework for hackathon tasks. It runs as seven fixed phases, from research to documentation. Each phase passes only a typed handoff artifact to the next, not the full history, keeping context small. The \textcolor{ModuleGreen}{\textbf{Budget Router}} reads the workspace state and predicts a per-phase control token covering token budget, time, reasoning effort, and repair rounds. The \textcolor{ModuleGreen}{\textbf{Deadline Framer}} combines the token with the cumulative execution log into a plain deadline instruction at the phase boundary, with no extra training. Figure \ref{fig:teaser} shows the pipeline. Our contributions are as follows:

\noindent \textbf{(1)} We present 0xClaw, a seven-phase framework that passes a typed handoff artifact between phases and forwards only what the next phase needs, from research through documentation.

\noindent \textbf{(2)} We introduce two budget controllers. The \textcolor{ModuleGreen}{\textbf{Budget Router}} predicts a per-phase control token from the workspace state, covering token budget, time, reasoning effort, and repair rounds. The \textcolor{ModuleGreen}{\textbf{Deadline Framer}} turns each token into natural-language deadline guidance without training, using the cumulative execution log at each phase boundary.

\noindent \textbf{(3)} Across 20 hackathon tasks and more than 200 agent runs, 0xClaw achieves the highest pass@1 (1.00) and the highest Novelty score across all baselines, while delivering comparable quality to the strongest baseline with 59\% fewer tokens.

%% file: 2_relatework.tex
\section{Related Work}
\label{sec:related}

\noindent \textbf{Open-ended agents.}
Early work on LLM agents automated individual stages such as code generation or literature summarization \cite{NEURIPS2024_5a7c9475}.
Open-ended generation has also reached multimodal conversational output \cite{song2026conversationalhumanaudiovisualtalking}.
The AI Scientist \cite{lu2024aiscientistfullyautomated, yamada2025aiscientistv2workshoplevelautomated} drives end-to-end research from idea to write-up.
AIDE \cite{jiang2025aideaidrivenexplorationspace} and SWE-agent \cite{NEURIPS2024_5a7c9475} traverse repositories and iteratively refine code.
General-purpose agent platforms include MetaGPT \cite{hong2024metagpt}, ResearchAgent \cite{baek-etal-2025-researchagent}, OpenHands \cite{wang2025openhands}, OpenHands-Versa \cite{soni2026coding}, AI-Researcher \cite{tang2026ai}, ARIS \cite{yang2026aris}, Hermes \cite{hermesagent2026}, OpenClaw \cite{openclaw2026}, and NanoBot \cite{nanobot2026}.
Adaptive workflow methods further refine how agents are composed: AFlow \cite{zhang2025aflowautomatingagenticworkflow}, agentic supernets \cite{zhang2025multiagentarchitecturesearchagentic}, and MasRouter \cite{yue-etal-2025-masrouter}; such composition by search echoes older bio-inspired optimization \cite{song2024sais}.
None of these systems controls per-phase resource budgets, and error cascades remain a known failure mode of long agent pipelines \cite{xie2026sparkfire}.
0xClaw treats hackathon execution as a phase-structured pipeline with typed handoffs and adds explicit per-phase budget and deadline control.

\noindent \textbf{Budget-aware reasoning and tool use.}
Token-budget methods compress reasoning at the response level.
TALE \cite{han-etal-2025-token} embeds an estimated token budget directly in the prompt.
SelfBudgeter \cite{li2026selfbudgeteradaptivetokenallocation} adapts token allocation per problem.
BATS \cite{liu2025budgetawaretooluseenableseffective} extends budget control to tool-using agents.
Constraint-driven schedulers \cite{wang2026timebudgetconstraintdrivenonline} jointly bound time and tokens for online agentic workflows.
These methods bound a single response, reasoning trace, or tool call.
None allocates budget across the distinct phases of a project.
The \textcolor{ModuleGreen}{\textbf{Budget Router}} learns a per-phase budget policy from hackathon execution logs and emits a compact control token for each phase.

\noindent \textbf{Deadline pressure on LLM agents.}
Stress and pressure shape agent behavior.
StressPrompt \cite{10.1609/aaai.v39i1.32053} shows that moderate prompt-level stress improves LLM performance on closed NLP tasks.
Pasichnyk \cite{pasichnyk2026yerkesdodson} reproduces the inverted-U pattern in multi-agent grid-world simulations.
Both match the Yerkes-Dodson inverted-U: moderate arousal helps, extremes hurt.
Real-time deadlines \cite{sehgal2026realtimedeadlinesrevealtemporal} show that LLM agents fail to track elapsed time in negotiation dialogue and need explicit deadline signals.
Latency-sensitive agents \cite{kang2025winfast} adapt model size and quantization to wall-clock pressure.
These study stress as a prompt, a constraint, or a temporal signal.
None converts a deadline into per-phase behavioral instructions for an open project workflow.
The \textcolor{ModuleGreen}{\textbf{Deadline Framer}} maps each control token into a qualitative deadline instruction injected at the phase boundary, with no numerical clocks or reinforcement learning.

%% file: 3_task.tex
\section{Task Definition}
\label{sec:task}

\begin{figure}[ht]
    \centering
    \includegraphics[width=\linewidth]{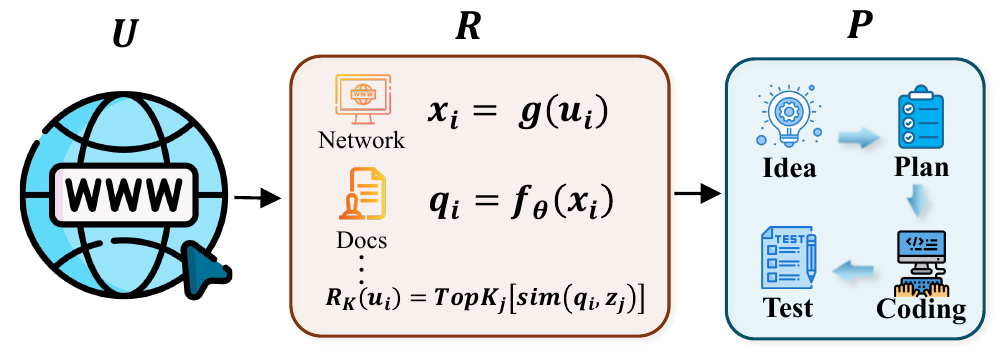}
    \caption{\textbf{Overview of the 0xClaw task.} The agent ingests problem-specification URLs, retrieves relevant context from a knowledge bank, and runs a seven-phase workflow from research to documentation under a shared token budget $B$ and time budget $T$.}
    \label{fig:task}
\end{figure}

As shown in Figure \ref{fig:task}, we formulate the hackathon task as a resource-constrained generation problem from web inputs $U$ to an executable product $P$. Given a set of $N$ problem-specification URLs $U = \{u_i\}_{i=1}^{N}$, a retrieval module $R$ parses each URL into a structured task context $x_i = g(u_i)$ that records the problem statement, deliverables, and evaluation criteria, then encodes it as a query $q_i = f_{\theta}(x_i)$. Given a corpus of $M$ hackathon examples, documents, and code snippets $\{z_j\}_{j=1}^{M}$, the module retrieves the top-$K$ most relevant items per URL:
\begin{equation}
R_K(u_i) = \operatorname{TopK}_{j}\bigl[\operatorname{sim}(q_i, z_j)\bigr].
\label{eq:retrieve}
\end{equation}
The retrieved context $R_K(U)$ then drives the 0xClaw workflow $\mathcal{A}$, which executes seven ordered phases from research to documentation to produce a final product:
\begin{equation}
P = \mathcal{A}\bigl(U,\, R_K(U);\, B,\, T\bigr),
\label{eq:task}
\end{equation}
where $B$ and $T$ denote the run-level token and time budgets. Beyond functional code, the task evaluates how well the agent retrieves useful context, allocates the shared budget across phases, controls project scope, and produces a feasible submission under explicit budget and deadline constraints.

%% file: 4_method.tex
\begin{figure*}[ht]
    \centering
    \includegraphics[width=\linewidth]{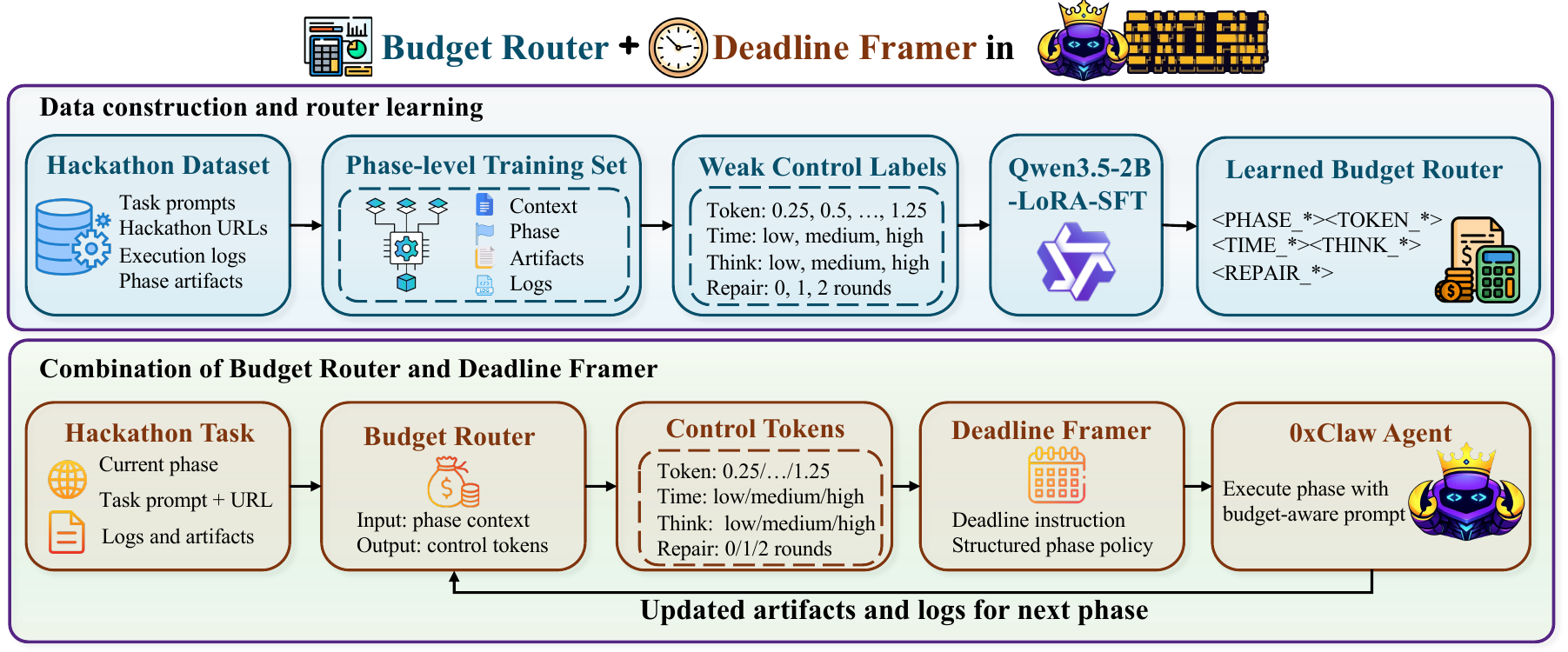}
    \caption{\textbf{The framework of 0xClaw.} The \textcolor{ModuleGreen}{\textbf{Budget Router}} learns per-phase control tokens from hackathon traces. The \textcolor{ModuleGreen}{\textbf{Deadline Framer}} converts each token into execution guidance for the seven-phase agent pipeline.}
    \label{fig:framework}
\end{figure*}

\section{Method}
\label{sec:method}

\subsection{0xClaw Framework}
\label{subsec:framework}

We instantiate the workflow $\mathcal{A}$ from Section \ref{sec:task} by decomposing agent control into two complementary layers (Figure \ref{fig:framework}). Let $\mathcal{P} = (p_1, \ldots, p_7)$ be the fixed phase order from research to documentation. The initial workspace is $\mathcal{W}_1 = \{U, R_K(U)\}$, the URLs and retrieved context from Section \ref{sec:task}. The cumulative log is empty, $L_{<1} = \emptyset$. Each phase $p_k$ reads workspace $\mathcal{W}_k$. It then writes a handoff artifact $\mathcal{H}_k$ (e.g., \texttt{ideas.json} for the idea phase, \texttt{project/} for coding) and an execution log entry $\ell_k$ that records realized token use. The two streams evolve as
\begin{equation}
\mathcal{W}_{k+1} = \mathcal{U}(\mathcal{W}_k, \mathcal{H}_k),\quad L_{<k+1} = L_{<k} \oplus \ell_k,
\label{eq:state}
\end{equation}
where $\mathcal{U}$ is a typed update that merges $\mathcal{H}_k$ into the workspace and $\oplus$ appends a log entry. A run terminates after $p_7$ or earlier if budget $B$ or $T$ is exhausted. The phase-level composite policy is
\begin{equation}
\Pi_k \;=\; \mathcal{M} \circ \mathcal{F} \circ \mathcal{R}_\theta,
\label{eq:composite}
\end{equation}
where $\mathcal{R}_\theta$ and $\mathcal{F}$ are invoked once at phase entry. The frozen main agent $\mathcal{M}$ is then sampled repeatedly within the phase under the conditioning $(c_k, m_k)$. The two controllers see disjoint information. $\mathcal{R}_\theta$ depends only on the current workspace, while $\mathcal{F}$ also reads the cumulative log $L_{<k}$. This split keeps the router Markovian and trainable from static traces. The framer then injects the cumulative-spend signal at the prompt boundary where the agent can actually consume it. Algorithm \ref{alg:0xclaw} gives the full procedure.

\subsection{Budget Router}
\label{subsec:budget}

The Budget Router $\mathcal{R}_\theta$ predicts a discrete five-field control tuple:
\begin{equation}
\begin{aligned}
c_k = \bigl\langle\, &\mathrm{PHASE}_k,\, \mathrm{TOKEN}_k,\, \mathrm{TIME}_k, \\
                      &\mathrm{THINK}_k,\, \mathrm{REPAIR}_k \,\bigr\rangle,
\end{aligned}
\label{eq:tuple}
\end{equation}
where $\mathrm{TOKEN}_k \in \{0.25, 0.5, 0.75, 1.0, 1.25\}$ scales the per-call max-tokens cap, $\mathrm{TIME}_k \in \{\textsc{low}, \textsc{medium}, \textsc{high}\}$ scales the timeout, $\mathrm{THINK}_k \in \{\textsc{off}, \textsc{low}, \textsc{high}\}$ sets reasoning effort, and $\mathrm{REPAIR}_k \in \{0, 1, 2\}$ caps repair rounds. The grammar admits $7 \times 5 \times 3 \times 3 \times 3 = 945$ tuples. We refer to $c_k$ as the control token of phase $k$.

\noindent\textbf{Project-relative supervision.} $\mathcal{R}_\theta$ is a Low-Rank Adaptation (LoRA) adapter \cite{hu2022lora} over Qwen3.5-2B. We use $\theta$ for the adapter parameters, distinct from the query encoder of Section \ref{sec:task}. Training data comes from the HackRep corpus of public hackathon repositories \cite{halmans2026hackrep}. Each project is expanded into seven phase-level instances and paired with a workspace feature vector (language, topics, repository size, README length, keyword group counts, scientific-content probability). Targets are produced by weakly supervised labeling functions \cite{ratner2017snorkel} over signals including code size, project duration, README structure, API and deployment complexity, test signals, commit churn, and team complexity. Phase scores are centered within each project before label assignment. This step rules out the trivial all-high-budget solution. A large project no longer maps to high budgets across every phase, but to a specific allocation pattern (e.g., coding-heavy versus research-heavy). The router therefore learns an allocation policy over phases, not a regression on absolute project size. At inference time the router operates on prompt-visible workspace features alone. The post-hoc signals that drive the labeling functions, such as final code size, commit churn, and deployment outcome, are by construction unavailable. The router learns a predictive mapping from prompt-time features to the labeling targets, not a recapitulation of training labels. Section \ref{sec:experiment} confirms this gap empirically.

\begin{algorithm}[ht]
\caption{0xClaw$(U,\, \mathcal{P};\, B,\, T)$: phase-aware budget routing and deadline framing}
\label{alg:0xclaw}
\begin{algorithmic}[1]
\Require Problem URLs $U$, phase order $\mathcal{P} = (p_1, \ldots, p_7)$, run budgets $B$ and $T$
\State $\mathcal{W}_1 \leftarrow \{U,\, R_K(U)\}$;\quad $L_{<1} \leftarrow \emptyset$
\For{$k = 1, \ldots, 7$}
    \State $c_k \leftarrow \mathcal{R}_\theta(p_k,\, \mathcal{W}_k)$ \Comment{control tuple, Eq. \ref{eq:tuple}}
    \State $m_k \leftarrow \mathcal{F}(c_k,\, L_{<k})$ \Comment{deadline instruction}
    \State $(\mathcal{H}_k,\, \ell_k) \leftarrow \mathcal{M}(p_k,\, \mathcal{W}_k,\, m_k;\, c_k)$ \Comment{run main agent under $c_k$, $m_k$}
    \State $\mathcal{W}_{k+1} \leftarrow \mathcal{U}(\mathcal{W}_k,\, \mathcal{H}_k)$;\quad $L_{<k+1} \leftarrow L_{<k} \oplus \ell_k$
\EndFor
\State \Return submission $P$ extracted from $\mathcal{W}_8$
\end{algorithmic}
\end{algorithm}

\noindent\textbf{Mapping to runtime.} The tuple $c_k$ maps deterministically to the agent's effective \texttt{ModelProfile} for phase $k$. The fields \texttt{max\_tokens}, \texttt{timeout}, \texttt{reasoning\_effort}, and \texttt{repair\_rounds} follow floor-clipped multiplication or fixed lookup against per-phase base values. A run-wide budget clamp then trims the phase ceiling to fit the remaining run budget. A safe default ($\textsc{token}{=}1.0$, $\textsc{time}{=}\textsc{medium}$, $\textsc{think}{=}\textsc{low}$, $\textsc{repair}{=}0$) is applied on parser failure.

\subsection{Deadline Framer}
\label{subsec:deadline}

$\mathcal{R}_\theta$ is Markovian on $(p_k, \mathcal{W}_k)$ and cannot react to budget overruns in prior phases. $\mathcal{F}$ adds that signal at the prompt layer. Given $c_k$ and the cumulative log $L_{<k}$, it produces a deadline instruction $m_k$ that conditions the main agent for phase $p_k$. $\mathcal{F}$ has no learned parameters and issues no LLM call.

\noindent\textbf{Pipeline state and pressure tier.} $\mathcal{F}$ summarizes $L_{<k}$ as a typed state
\begin{equation}
\sigma_k = \bigl\{(p_j,\, B_j^{\mathrm{pred}},\, B_j^{\mathrm{used}}) : j < k\bigr\},
\label{eq:sigma}
\end{equation}
where $B_j^{\mathrm{pred}}$ is the per-call max-tokens cap applied for phase $j$ and $B_j^{\mathrm{used}}$ is its realized completion-token spend. To prevent short prior completions from appearing to free budget for later phases, $\mathcal{F}$ clips $B_j^{\mathrm{used}} \leftarrow \max(B_j^{\mathrm{used}},\, B_j^{\mathrm{pred}})$ before computing pressure. The pair $(c_k, \sigma_k)$ is then mapped to a discrete pressure tier that captures how tight cumulative spend is at phase $k$ relative to the planned schedule. The tier modulates the reading of $\mathrm{TIME}_k$. The same $\mathrm{TIME}_k = \textsc{high}$ tag is read more strictly under historical overspending than under nominal spending.

\noindent\textbf{Tier-based satisficing.} From the tier together with $\mathrm{TOKEN}_k$, $\mathcal{F}$ derives a structured policy that names the intended execution scope and the stop policy. Looser tiers permit full scope and quality-first behavior. Tighter tiers progressively narrow the scope and stop earlier (e.g., \emph{stop after first runnable artifact} under tight pressure), in the spirit of satisficing under resource pressure \cite{simon1955behavioral}. $\mathcal{F}$ renders this policy into $m_k$ as imperative prose. At phase entry $m_k$ is concatenated with the phase command into the main agent's user message. Numerical budgets are omitted from $m_k$ by design. Frozen agents track numerical resource state poorly \cite{sehgal2026realtimedeadlinesrevealtemporal}. Qualitative tiers instead act as a satisficing handle the agent can actually use.

%% file: 5_experiment.tex
\section{Experiments}
\label{sec:experiment}

\subsection{Experimental Setup}
\label{subsec:setup}

We evaluate 0xClaw in two layers. Layer 1 trains the Budget Router on hackathon traces and measures offline policy accuracy. Layer 2 runs the full controller stack on 20 unseen hackathons against ten agent baselines.

\noindent\textbf{Budget Router.} The router is a LoRA \cite{hu2022lora} adapter over Qwen3.5-2B, trained on 50{,}669 HackRep \cite{halmans2026hackrep} projects (2{,}819/2{,}823 val/test) with weakly supervised control tuples following Section \ref{subsec:budget}. It predicts the five-field control tuple in Eq. \ref{eq:tuple}. We compare against four non-neural baselines: \textbf{static default}, \textbf{phase majority}, \textbf{feature heuristic} and a \textbf{lightweight ML decision-table classifier}, together with Qwen3.5-2B zero-shot and few-shot prompting and cross-model prompting checks on three foundation models (Appendix Table \ref{tab:budgetrouter_prompt_appendix}). HackRep filtering, label construction, training hyperparameters, and baseline mechanics are in Appendix \ref{subsec:setup-router-details}.

\begin{figure*}[ht]
    \centering
    \includegraphics[width=\linewidth]{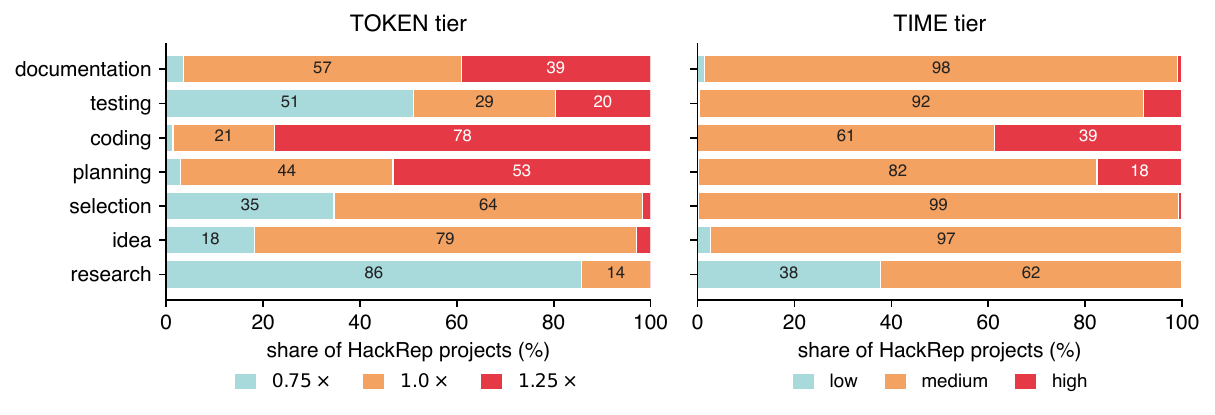}
    \caption{\textbf{HackRep per-phase budget distribution.} Share of HackRep projects falling in each TOKEN tier (left) and TIME tier (right), broken down by phase. TOKEN demand shifts from $0.75\times$ dominant in research to $1.25\times$ dominant in coding; TIME pressure peaks at coding ($39\%$ high) and planning ($18\%$ high).}
    \label{fig:phase_budget_dist}
\end{figure*}

\noindent\textbf{Hackathon benchmark.} Twenty completed public hackathons disjoint from HackRep span web apps, data tools, generative interfaces, and developer tooling. Agents receive only the competition URL and task description; winner entries are withheld at runtime and used solely for contamination checks. We compare ten agent baselines: OpenClaw \cite{openclaw2026}, OpenHands \cite{wang2025openhands}, OpenHands-Versa \cite{soni2026coding}, AI-Researcher \cite{tang2026ai}, ARIS \cite{yang2026aris}\footnote{We adapt ARIS to engineering tasks; the supplementary material refers to this adaptation as \texttt{Auto-claude-code-research-in-sleep}.}, Hermes-agent \cite{hermesagent2026}, OpenCode \cite{opencode2026}, Copilot CLI \cite{copilotcli2026}, Claude Code \cite{claudecode2026}, and Codex \cite{codex2026}. All share the DeepSeek V4 Flash backbone, isolating the controller contribution from base-model strength. Run protocol and contamination control are in Appendix \ref{subsec:setup-eval}.

\noindent\textbf{Evaluation.} Outputs are scored by Claude Opus 4.7 (temperature 0, thinking disabled) on anonymized, order-randomized inputs \cite{zheng2023judging,wang2023large}. \textbf{Quality} is a six-component composite (Relative Improvement to Human, Logical Lines of Code (LLoC), Novelty, Usefulness, Semantic Alignment, Distance); \textbf{Gate} ($n/20$) requires all seven phase artifacts together with a smoke-test pass \cite{song2026dataverificationfuturequantum}; \textbf{pass@1} \cite{chen2021evaluating} is the fraction whose first end-to-end run is Gate-passing.
We score the first run only, prioritizing validity over probabilistic scaling \cite{song2026positionquantumprogramgeneration}. The deterministic Gate and pass@1 metrics triangulate the judge-driven quality result. Component definitions and judge protocol are in Appendix \ref{subsec:setup-eval}.

\subsection{Budget Router Policy Evaluation}
\label{subsec:budget_eval}

\begin{table*}[t]
\centering
\renewcommand{\arraystretch}{1.2}
\normalsize
\setlength{\tabcolsep}{4pt}
\resizebox{\linewidth}{!}{
\begin{tabular}{lccccccc}
\toprule
\textbf{Method} & Exact $\uparrow$ & TOKEN $\uparrow$ & TIME $\uparrow$ & THINK $\uparrow$ & REPAIR $\uparrow$ & Token MAE $\downarrow$ & Average $\uparrow$ \\
\midrule
Static default & 0.3617 & 0.4380 & 0.8424 & 0.6844 & 0.7104 & 0.5620 & 0.6074 \\
Phase majority & 0.5260 & 0.6640 & 0.8424 & 0.8173 & 0.8283 & 0.3723 & 0.7356 \\
Feature heuristic & 0.4549 & 0.5684 & 0.8290 & 0.7711 & 0.7930 & 0.4921 & 0.6833 \\
Lightweight ML & \underline{0.6656} & \underline{0.7531} & \underline{0.9067} & \underline{0.8629} & \underline{0.8911} & \underline{0.2527} & \underline{0.8159} \\
\midrule
Qwen3.5-2B zero-shot & 0.0029 & 0.0640 & 0.7066 & 0.2490 & 0.6922 & 1.7503 & 0.3429 \\
Qwen3.5-2B few-shot & 0.3486 & 0.4393 & 0.7620 & 0.6844 & 0.6927 & 0.5607 & 0.5854 \\
\midrule
\rowcolor{lightyellow}
\textbf{Qwen3.5-2B LoRA SFT} ({\textbf{\color{red}Ours}})
& \twolinegain{\textbf{0.9301}}{\small+39.74\%}
& \twolinegain{\textbf{0.9530}}{\small+26.54\%}
& \twolinegain{\textbf{0.9743}}{\small+7.46\%}
& \twolinegain{\textbf{0.9710}}{\small+12.53\%}
& \twolinegain{\textbf{0.9806}}{\small+10.04\%}
& \twolinegain{\textbf{0.0470}}{\small-81.40\%}
& \twolinegain{\textbf{0.9618}}{\small+17.88\%} \\
\bottomrule
\end{tabular}
}
\caption{\textbf{Budget Router policy evaluation.} Offline accuracy on the held-out test set. Values are on a 0--1 scale; Token MAE (mean absolute error) is lower-is-better. Red annotations on the final row mark relative gains over Lightweight ML, the strongest baseline without supervised fine-tuning (SFT).}
\label{tab:budgetrouter_offline}
\end{table*}

We evaluate the router on a fixed 1{,}000-instance test subset, averaged over five complete runs. Training dynamics are in Figure \ref{fig:training-loss}, and prompting baselines for additional foundation models are in Appendix Table \ref{tab:budgetrouter_prompt_appendix}. Every method in Table \ref{tab:budgetrouter_offline} reaches a parse rate of 1.000 except Qwen3.5-2B zero-shot (0.9931), so we omit the parse column and report the structured-prediction metrics directly.

The LoRA router dominates every non-neural baseline (Table \ref{tab:budgetrouter_offline}). Average accuracy rises from 0.8159 (Lightweight ML) to 0.9618, a relative gain of 17.88\%. Exact Match jumps from 0.6656 to 0.9301, Token Accuracy from 0.7531 to 0.9530, and Token MAE drops from 0.2527 to 0.0470, an 81.40\% reduction. The router does not collapse to a single majority class. It learns the mapping from phase and workspace context to a discrete control tuple.

Figure \ref{fig:phase_budget_dist} shows the resulting label distribution. The TOKEN tier shifts from $0.75\times$ dominant in research ($86\%$) to $1.25\times$ dominant in coding ($78\%$), with planning sitting at $53\%$ at $1.25\times$. The TIME tier is mostly medium, except for coding ($39\%$ high) and planning ($18\%$ high). These phase-conditioned distributions are the pattern the Budget Router needs to learn.

Prompting alone does not solve budget routing. Qwen3.5-2B zero-shot and few-shot both underperform every non-neural baseline on the structured fields. Larger foundation models behave the same: GPT-5.4-mini, DeepSeek V4 Flash, and Z.ai GLM-5.1 all stay below 0.55 average accuracy across prompting setups (Appendix Table \ref{tab:budgetrouter_prompt_appendix}). Structured control prediction needs supervised fine-tuning (SFT).

\begin{table*}[t]
\centering
\renewcommand{\arraystretch}{1.2}
\normalsize
\setlength{\tabcolsep}{4pt}
\resizebox{\linewidth}{!}{
\begin{tabular}{lccccccc}
\toprule
\textbf{Method} & Research $\uparrow$ & Idea $\uparrow$ & Selection $\uparrow$ & Planning $\uparrow$ & Coding $\uparrow$ & Testing $\uparrow$ & Documentation $\uparrow$ \\
\midrule
Static default & 0.1440 & \underline{0.7830} & 0.6250 & 0.4380 & 0.0000 & 0.0000 & 0.5420 \\
Phase majority & 0.4800 & \underline{0.7830} & 0.6250 & 0.3610 & 0.3890 & 0.5020 & 0.5420 \\
Feature heuristic & 0.4180 & 0.6450 & 0.5500 & 0.4130 & 0.4980 & 0.2480 & 0.4120 \\
Lightweight ML & \underline{0.5810} & 0.7810 & \underline{0.6900} & \underline{0.5990} & \underline{0.6960} & \underline{0.6590} & \underline{0.6530} \\
\midrule
Qwen3.5-2B zero-shot & 0.0000 & 0.0000 & 0.0180 & 0.0020 & 0.0000 & 0.0000 & 0.0000 \\
Qwen3.5-2B few-shot & 0.1270 & 0.7220 & 0.6200 & 0.4350 & 0.0000 & 0.0110 & 0.5250 \\
\midrule
\rowcolor{lightyellow}
\textbf{Qwen3.5-2B LoRA SFT} ({\textbf{\color{red}Ours}})
& \twolinegain{\textbf{0.9210}}{\small+58.52\%}
& \twolinegain{\textbf{0.9460}}{\small+20.82\%}
& \twolinegain{\textbf{0.9390}}{\small+36.09\%}
& \twolinegain{\textbf{0.9140}}{\small+52.59\%}
& \twolinegain{\textbf{0.9390}}{\small+34.91\%}
& \twolinegain{\textbf{0.9320}}{\small+41.43\%}
& \twolinegain{\textbf{0.9200}}{\small+40.89\%} \\
\bottomrule
\end{tabular}
}
\caption{\textbf{Per-phase exact match of Budget Router.} Exact Match for each of the seven phases on the held-out test set. Red subscripts on the final row mark relative gains over the strongest non-SFT baseline per phase.}
\label{tab:budgetrouter_phase_exact}
\end{table*}

Table \ref{tab:budgetrouter_phase_exact} reports per-phase Exact Match. The router clears 0.91 on every phase and gains 20.8--58.5\% relative to the strongest non-SFT baseline per phase, or 16--34 absolute points. The largest gain is on research (+58.52\%), where static and phase-majority baselines hover near 0.14--0.48 because the research phase has high label entropy. Per-phase uniformity rules out the explanation that the router fits a few easy phases.

\subsection{Hackathon Benchmark}
\label{subsec:hackathon_results}

\begin{table*}[t]
\centering
\renewcommand{\arraystretch}{1.2}
\normalsize
\setlength{\tabcolsep}{4pt}
\resizebox{\linewidth}{!}{
\begin{tabular}{lcccccccccc}
\toprule
Agent & Complete$\uparrow$ & Gate$\uparrow$ & Quality$\uparrow$ & Avg.\ Tokens$\downarrow$ & LLoC & Novelty$\uparrow$ & Usefulness$\uparrow$ & Align$\uparrow$ & Distance$\uparrow$ & pass@1$\uparrow$ \\
\midrule
OpenClaw & \textbf{20/20} & 16/20 & 72.6 & 1.68M & 757.9 & 49.7 & 76.9 & 77.4 & 97.0 & 0.80 \\
OpenHands & \textbf{20/20} & 16/20 & 72.2 & 2.19M & 827.5 & \underline{51.0} & 76.7 & 77.3 & 96.4 & 0.80 \\
OpenHands-Versa & 18/20 & 11/20 & 69.5 & 2.24M & 632.2 & 50.0 & 74.3 & 74.7 & 97.2 & 0.55 \\
AI-Researcher & 17/20 & 13/20 & 65.5 & 1.15M & 1478.6 & 42.2 & 70.1 & 71.4 & \textbf{97.9} & 0.65 \\
ARIS & \textbf{20/20} & \underline{19/20} & 74.6 & 4.32M & 1604.7 & 48.1 & 78.2 & \underline{77.7} & 97.1 & \underline{0.95} \\
Hermes-agent & \underline{19/20} & 15/20 & 72.7 & 3.91M & 1244.7 & 48.7 & 76.7 & 76.9 & 96.5 & 0.75 \\
OpenCode & \textbf{20/20} & 9/20 & 68.1 & \textbf{0.89M} & 442.5 & 47.7 & 73.5 & 73.5 & \underline{97.6} & 0.45 \\
Copilot CLI & \textbf{20/20} & 18/20 & 71.4 & \underline{1.04M} & 638.0 & 49.8 & 76.5 & 76.1 & 96.9 & 0.90 \\
Claude Code & \textbf{20/20} & \textbf{20/20} & \textbf{77.1} & 9.17M & 1643.2 & 47.4 & \textbf{81.2} & \textbf{78.4} & 97.1 & \textbf{1.00} \\
Codex & \textbf{20/20} & 10/20 & 67.9 & 5.00M & 651.1 & 49.9 & 74.0 & 74.9 & 96.7 & 0.50 \\
\midrule
\rowcolor{lightyellow}
\textbf{0xClaw-BR+DF} ({\textbf{\color{red}Ours}})
& \textbf{20/20}
& \textbf{20/20}{\large\textcolor{red}{$_{+1}$}}
& \underline{77.0}{\large\textcolor{red}{$_{+2.4}$}}
& \save{3.72M}{14}
& 1365.9
& \textbf{51.9}{\large\textcolor{red}{$_{+3.8}$}}
& \underline{80.9}{\large\textcolor{red}{$_{+2.7}$}}
& 76.7
& 96.7
& \textbf{1.00}{\large\textcolor{red}{$_{+0.05}$}} \\
\bottomrule
\end{tabular}
}
\caption{\textbf{Hackathon benchmark.} Agent results across 20 tasks. Red subscripts on the final row mark gains over ARIS, the second-strongest baseline, in absolute units except Avg.\ Tokens, which is a relative reduction. BR and DF denote Budget Router and Deadline Framer. Runtime metrics are in Appendix Table \ref{tab:runtime_appendix}; ablations in Table \ref{tab:ablation_budget_deadline}.}
\label{tab:hackathon_main}
\end{table*}

As shown in Table \ref{tab:hackathon_main}, under the Claude Opus 4.7 judge, 0xClaw reaches the highest pass@1 and near-best Quality across the 20 tasks. Quality is 77.0, only 0.1 lower than Claude Code (77.1), the strongest baseline, and +2.4 over ARIS, the second best baseline. pass@1 reaches 1.00, matching Claude Code, with ARIS at 0.95. Gate pass rate is 20/20, one above ARIS.

Quality gains come without proportional token spend. 0xClaw uses 3.72M tokens on average, 59.4\% fewer than Claude Code (9.17M) and 14\% fewer than ARIS (4.32M). Lighter baselines such as OpenCode (0.89M) and Copilot CLI (1.04M) use fewer tokens but stop earlier, giving Quality scores 5.6--8.9 points below 0xClaw. Quality per token, the ratio that captures this trade-off, is 20\% higher for 0xClaw than for ARIS.

0xClaw scores 80.9 on Usefulness, only 0.3 below Claude Code and 2.7 above ARIS (78.2). Novelty is 51.9, the highest in the column, 0.9 above OpenHands (51.0). Semantic Alignment and Distance stay within 2 points of the leading baselines, indicating outputs remain aligned with the task while staying distant from the winning reference. The wall-clock cost is about 2.5$\times$ ARIS, driven by per-run router inference and longer controlled execution. The full breakdown is in Appendix Table \ref{tab:runtime_appendix}.
Results under a second judge, GPT-5.5, are in Appendix Table \ref{tab:hackathon_main_openai_judge}.

\noindent \textbf{Statistical analysis.} Wilson 95\% confidence intervals \cite{wilson1927} for pass@1 give $[0.84, 1.00]$ for 0xClaw, $[0.76, 0.99]$ for ARIS, and $[0.53, 0.89]$ for Hermes-agent. The 0xClaw lower bound (0.84) sits above the point estimates of seven of the ten baselines. The remaining systems cluster near the binary ceiling, which reflects pass@1 saturation rather than a non-significant gap, so we base the discriminative comparison on Quality. A paired Wilcoxon signed-rank test \cite{wilcoxon1945,demsar2006} on per-task Quality against ARIS over the 20 tasks yields $W = 121.5$, $p = 0.002$ (one-sided, exact), with paired Cohen's $d_z = 0.70$. 0xClaw beats ARIS on 13 of the 20 tasks, ties on 4, and loses on 3. Per-task scores are released with the code so the test can be reproduced exactly.

\subsection{External Coding Benchmarks}
\label{subsec:external}
To test generalization beyond hackathons, we sample 20 tasks from each of three external coding benchmarks: Aider \cite{aider_polyglot_benchmark}, CanItEdit \cite{cassano2023can}, and SWE-bench \cite{jimenez2024swe} (Table \ref{tab:external_coding_benchmarks}).
All systems use the same DeepSeek V4 Flash backbone as the main benchmark; the only difference is the agent platform: OpenCode, Codex, and 0xClaw. 0xClaw achieves pass@1 of 1.00, 0.80, and 0.90 on the three subsets. On these benchmarks, which lack the open goals and hard deadlines that 0xClaw's controllers target, 0xClaw transfers without degradation, matching or slightly exceeding both CLI baselines under the same backbone.
\begin{table}[ht]
\centering
\renewcommand{\arraystretch}{1.2}
\small
\setlength{\tabcolsep}{6pt}
\begin{tabular}{lccc}
\toprule
Agent & Aider$\uparrow$ & CanItEdit$\uparrow$ & SWE-bench$\uparrow$ \\
\midrule
OpenCode & \textbf{1.00} & \underline{0.75} & \underline{0.80} \\
Codex & \textbf{1.00} & \underline{0.75} & \underline{0.80} \\
\rowcolor{lightyellow}
\textbf{0xClaw} ({\textbf{\color{red}Ours}})
& \textbf{1.00}
& \textbf{0.80}
& \textbf{0.90} \\
\bottomrule
\end{tabular}
\caption{\textbf{External coding benchmarks.} Pass@1 results on Aider, CanItEdit, and SWE-bench. The best result is bolded and the second-best result is underlined.}
\label{tab:external_coding_benchmarks}
\end{table}

\subsection{Ablation Study}
\label{subsec:ablation}

\begin{table*}[t]
\centering
\renewcommand{\arraystretch}{1.2}
\normalsize
\setlength{\tabcolsep}{4pt}
\resizebox{\linewidth}{!}{
\begin{tabular}{lcc|cccccccccc}
\toprule
\textbf{Variant} & \textbf{BR} & \textbf{DF} & Complete$\uparrow$ & Gate$\uparrow$ & Quality$\uparrow$ & Avg.\ Tokens$\downarrow$ & LLoC & Novelty$\uparrow$ & Usefulness$\uparrow$ & Align$\uparrow$ & Distance$\uparrow$ & pass@1$\uparrow$ \\
\midrule
Native & -- & -- & \textbf{20/20} & 18/20 & 75.0 & 4.13M & 1245.5 & 51.4 & 79.2 & \textbf{78.0} & \underline{95.8} & 0.90 \\
DF-only & -- & \checkmark & \textbf{20/20} & \underline{19/20} & 75.5 & \textbf{3.25M} & 1400.5 & 50.2 & 79.5 & 76.5 & 95.0 & \underline{0.95} \\
BR-only & \checkmark & -- & \textbf{20/20} & \textbf{20/20} & \underline{76.9} & 3.82M & 1380.0 & \textbf{52.8} & \textbf{81.0} & \underline{77.6} & 95.4 & \textbf{1.00} \\
\rowcolor{lightyellow}
\textbf{BR+DF} ({\textbf{\color{red}Ours}}) & \checkmark & \checkmark
& \textbf{20/20}
& \textbf{20/20}{\large\textcolor{red}{$_{+2}$}}
& \textbf{77.0}{\large\textcolor{red}{$_{+2.0}$}}
& \save{3.72M}{10}
& 1365.9
& \underline{51.9}
& \underline{80.9}{\large\textcolor{red}{$_{+1.7}$}}
& 76.7
& \textbf{96.7}{\large\textcolor{red}{$_{+0.9}$}}
& \textbf{1.00}{\large\textcolor{red}{$_{+0.10}$}} \\
\bottomrule
\end{tabular}
}
\caption{\textbf{Ablation on Budget Router (BR) and Deadline Framer (DF).} A \checkmark{} indicates the module is enabled. Red subscripts on the final row mark gains over the no-module baseline (top row) in absolute units except Avg.\ Tokens, which is a relative reduction. Runtime metrics are in Appendix Table \ref{tab:runtime_appendix}.}
\label{tab:ablation_budget_deadline}
\end{table*}

We compare four variants: \textbf{Native} (no controller), \textbf{DF-only} (Deadline Framer only), \textbf{BR-only} (Budget Router only), and \textbf{BR+DF} (both).

The Budget Router and the Deadline Framer are complementary. BR+DF reaches Quality 77.0 with 3.72M tokens. DF-only cuts tokens by 21\% over Native (4.13M$\to$3.25M) at near-identical Quality (75.0$\to$75.5), a direct empirical signature of the satisficing mechanism in Section \ref{sec:method}: under deadline framing the agent commits to a smaller scope without quality collapse. BR-only matches BR+DF on Quality (76.9 vs.\ 77.0) but uses more tokens (3.82M) because the agent keeps exploring when no deadline frame is given. Combining the two cuts token use by 10\% over Native, raises Gate pass to 20/20, and lifts pass@1 from 0.90 to 1.00.

\subsection{Discussion}
\label{subsec:discussion}

In open hackathons, agents can trade arbitrarily many tokens and seconds for marginal Quality gains. 0xClaw makes that trade explicit by separating phase budget from scope. The \textcolor{ModuleGreen}{\textbf{Budget Router}} decides token spend per phase. The \textcolor{ModuleGreen}{\textbf{Deadline Framer}} decides scope through qualitative deadline cues. The two are complementary: Budget Router alone keeps Quality but spends more tokens, Deadline Framer alone saves tokens at unchanged Quality, and together they reach the highest Quality, Gate, and pass@1 among all 0xClaw variants. The remaining cost is wall-clock: about 2.5$\times$ ARIS, attributable to router inference and longer controlled execution. 0xClaw is therefore best suited to token-constrained or quality-critical settings where the wall-clock overhead is amortized over a fixed task budget. Latency-sensitive deployments can mitigate the gap by distilling the router to a smaller policy and batching router inference, as discussed in Section \ref{sec:limit}.

%% file: 6_conclusion.tex
\section{Conclusion}
\label{sec:conclusion}

We present 0xClaw, a seven-phase agent framework that decouples resource allocation from behavioral framing under hard deadlines: the Budget Router learns per-phase control tuples via a LoRA-adapted Qwen3.5-2B trained on weakly supervised HackRep traces, and the Deadline Framer converts each tuple with cumulative spend into a qualitative deadline instruction for the main agent. On 20 real hackathon tasks, the system achieves a perfect 1.00 pass@1 and a mean quality score of 77.0, essentially matching the strongest baseline, Claude Code (77.1), while using 59\% fewer tokens. This separation improves both quality and token efficiency on open-ended agent tasks, with no changes to the underlying agent.

%% file: 7_limitation.tex
\section{Limitations}
\label{sec:limit}

Budget Router labels are weak-supervision targets derived from repository-level signals in HackRep \cite{halmans2026hackrep}, the largest publicly available hackathon corpus. They are calibrated to Devpost-style web and software competitions; transfer to hardware-heavy or multi-week tracks is future work. The benchmark contains 20 tasks. Wilson 95\% confidence intervals on pass@1 and paired Wilcoxon tests on per-task \textbf{Quality} (Section \ref{subsec:hackathon_results}) address the finite-sample concern, and we release per-task scores for reproduction. 0xClaw spends about 2.5$\times$ the wall-clock time of ARIS, driven by per-phase router inference and longer controlled execution; it suits token-constrained or quality-critical settings rather than latency-sensitive single-run use, with router distillation and batched inference as follow-ups. Phases run in fixed monotonic order, which enforces structural firebreaks and keeps per-phase control tractable. Tasks that revisit early decisions, such as research-style hypothesis loops, fall outside this design; bounded backtracking is a natural extension. \textbf{Quality} comes from a frozen LLM judge (Claude Opus 4.7) on anonymized, order-randomized outputs. The deterministic metrics Gate and pass@1 corroborate it, so the judge is not the sole arbiter.

%% file: 8_ethical.tex
\section{Ethical Considerations}
\label{sec:ethical}

Training data for the Budget Router come from the publicly released HackRep corpus, from which we extract aggregate repository signals rather than individual user identities. The hackathon benchmark uses publicly available competition pages and submissions, with no human subjects involved. Agent outputs are anonymized before LLM-judge scoring, and the trained adapter, code, and evaluation scripts are released with the paper.

%% file: 9_acknowledgments.tex
\section{Acknowledgments}
\label{sec:ack}
Many thanks to UK AI Agent Lab and Z.ai for early hackathon product support. Thanks to Minghan Xiao (Co-founder of UK AI Agent Lab) and Damian Zhang (CEO of Z.ai UK) for early discussions. Thanks to the Imperial College Centre for Cryptocurrency Research and Engineering for device support. Use of AI assistants only in proofreading and \LaTeX~debugging in this paper. The 0xClaw (research stage and hackathon stage both) project lead is Junhao Song, who is a computing research PhD student fully funded by the Hitachi-Imperial Centre for Decarbonisation and Natural Climate Solutions, a collaboration between Hitachi Ltd, Hitachi Europe and Imperial College London.

%% file: appendix.tex
\newpage
\appendix

\section{Appendix}
\label{sec:appendix}

\subsection{Budget Router Setup Details}
\label{subsec:setup-router-details}

\noindent\textbf{HackRep filtering and split.} HackRep contains 100{,}356 hackathon GitHub repositories. After filtering for README length, commit count, abnormal duration, and archive status, 56{,}311 valid projects remain. We split projects 90/5/5 into 50{,}669/2{,}819/2{,}823 for train, validation, and test. Each project is segmented into the seven phases of research, idea, selection, planning, coding, testing, and documentation.

\noindent\textbf{Weak-supervision labels.} HackRep has no token-budget labels. We estimate a per-phase workload score from code size, project duration, README structure, API and deployment complexity, test signals, commit churn, and team complexity. Subtracting the project-level seven-phase mean from each phase prevents the trivial all-high-budget solution. Scores are mapped to a discrete control tuple. A coding-phase label, for example, looks like:

\begin{center}
\setlength{\fboxsep}{5pt}
\fbox{
\begin{minipage}{0.90\linewidth}
\centering
\footnotesize\ttfamily
\textless PHASE\_CODING\textgreater
\textless TOKEN\_1.0X\textgreater
\textless TIME\_MEDIUM\textgreater\\
\textless THINK\_LOW\textgreater
\textless REPAIR\_1\textgreater
\end{minipage}
}
\end{center}

\textsc{token} scales the per-call max-tokens cap, \textsc{time} scales the timeout, \textsc{think} sets reasoning effort, and \textsc{repair} caps repair rounds.

\noindent\textbf{Training.} Training and validation instances are subsampled from the project-level splits: we use 50{,}000 phase-level instruction examples for training, 4{,}096 for validation, and a fixed 1{,}000-instance subset of the test split for evaluation, with a maximum sequence length of 1{,}024. The adapter is trained for one epoch with LoRA rank 16, alpha 32, dropout 0.05, learning rate $2{\times}10^{-4}$, gradient accumulation 16, and a fixed seed. Training runs on an NVIDIA RTX 5090 (32GB) workstation with an Intel Core Ultra 9 285K and 64GB RAM.

\noindent\textbf{Router baselines.} \textbf{Static default} emits the same control tuple for every phase, a fixed-budget sanity baseline \cite{metz2015comparing}. \textbf{Phase majority} predicts the per-phase majority tuple of the training split \cite{metz2015comparing}. \textbf{Feature heuristic} applies labeling-function-style rules over prompt-visible repository features such as duration, repo size, README length, commits, contributors, language, topics, and keyword counts \cite{ratner2017snorkel}. \textbf{Lightweight ML} is a pure-Python backoff decision-table classifier that discretizes the same features, builds feature-conjunction tables, and backs off to less specific signatures and finally to global majority when support is too low \cite{kohavi1995power}. Qwen3.5-2B zero-shot and few-shot prompting probe the foundation model without fine-tuning.

\noindent\textbf{Deadline Framer.} The framer needs no training. It reads the router's control tuple together with the cumulative execution log, maps \textsc{token}$\times$\textsc{time} to a discrete pressure tier, and renders a natural-language deadline instruction together with a structured policy summary.

\begin{figure*}[ht]
    \centering
    \includegraphics[width=0.765\linewidth]{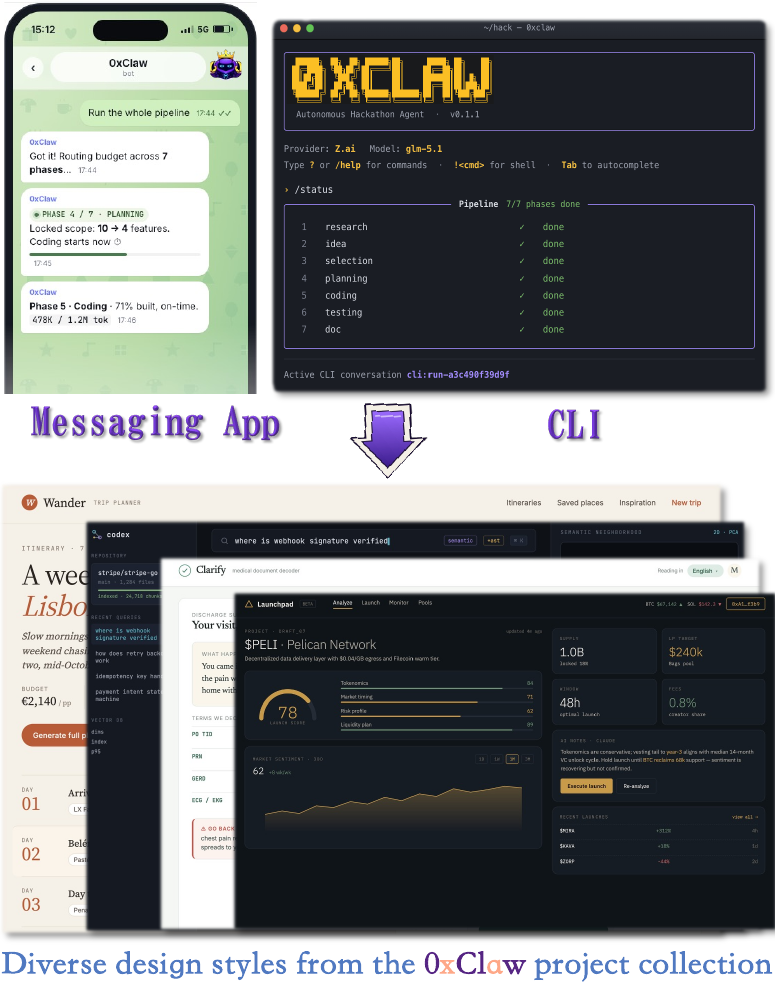}
    \caption{\textbf{Deployment surfaces of 0xClaw.} Top left: a messaging-app channel that reports phase progress, locked scope, and per-phase token usage. Top right: the command-line interface, where \texttt{/status} reports the seven-phase pipeline and per-phase completion. Bottom: example front-ends from generated projects.}
    \label{fig:interface}
\end{figure*}

\subsection{Evaluation Details}
\label{subsec:setup-eval}

\noindent\textbf{Hackathon protocol.} Inputs to each agent contain only the competition URL, the task description, and the expected outputs. We exclude winning entries, winner URLs, submission galleries, and any top-1 reference to keep the agent's outputs uncontaminated. Winner information is used only at evaluation time to verify that the agent does not regenerate the winning solution. None of the 20 competitions or their repositories appear in HackRep, so the router's training data and the benchmark share no source repositories. Each baseline runs its native agent loop, and we ask it to organize the output into the same seven phase artifacts at submission time without modifying its internal control flow, prompts, or tool selection.

\noindent\textbf{LLM judge.} The judge is Claude Opus 4.7 with temperature 0 and thinking disabled. Outputs are anonymized to remove agent identity before judging \cite{zheng2023judging}, and we randomize within-batch order to mitigate position bias \cite{wang2023large}. A second judge, GPT-5.5, keeps Claude Code strongest (85.7) and places 0xClaw-BR+DF level with ARIS (84.8, Table \ref{tab:hackathon_main_openai_judge}). The deterministic non-judge metrics Gate and pass@1 triangulate the judge-driven Quality result and remain unaffected by judge preferences.

\noindent\textbf{Quality components.} Quality scores combine Relative Improvement to Human and LLoC \cite{zhang2026mlrc}, Novelty \cite{qiu2025ai, si2025can}, Usefulness (covering technical feasibility) \cite{falk2025hackathons}, and Semantic Alignment and Distance \cite{falk2025hackathons, reimers2019sentence}.

\noindent\textbf{Gate and pass@$k$.} Gate is the fraction of tasks where the submission contains all seven required artifacts and the generated project builds and runs a smoke test, reported as $n/20$. Following \citet{chen2021evaluating}, we define pass@1 and pass@$k$ as the fraction of tasks where the agent's first (or any of the first $k$) end-to-end run produces a Gate-passing submission.

\subsection{Deployment and Training Artifacts}
\label{subsec:appendix-artifacts}

\begin{figure*}[htbp]
    \centering
    \includegraphics[width=\linewidth]{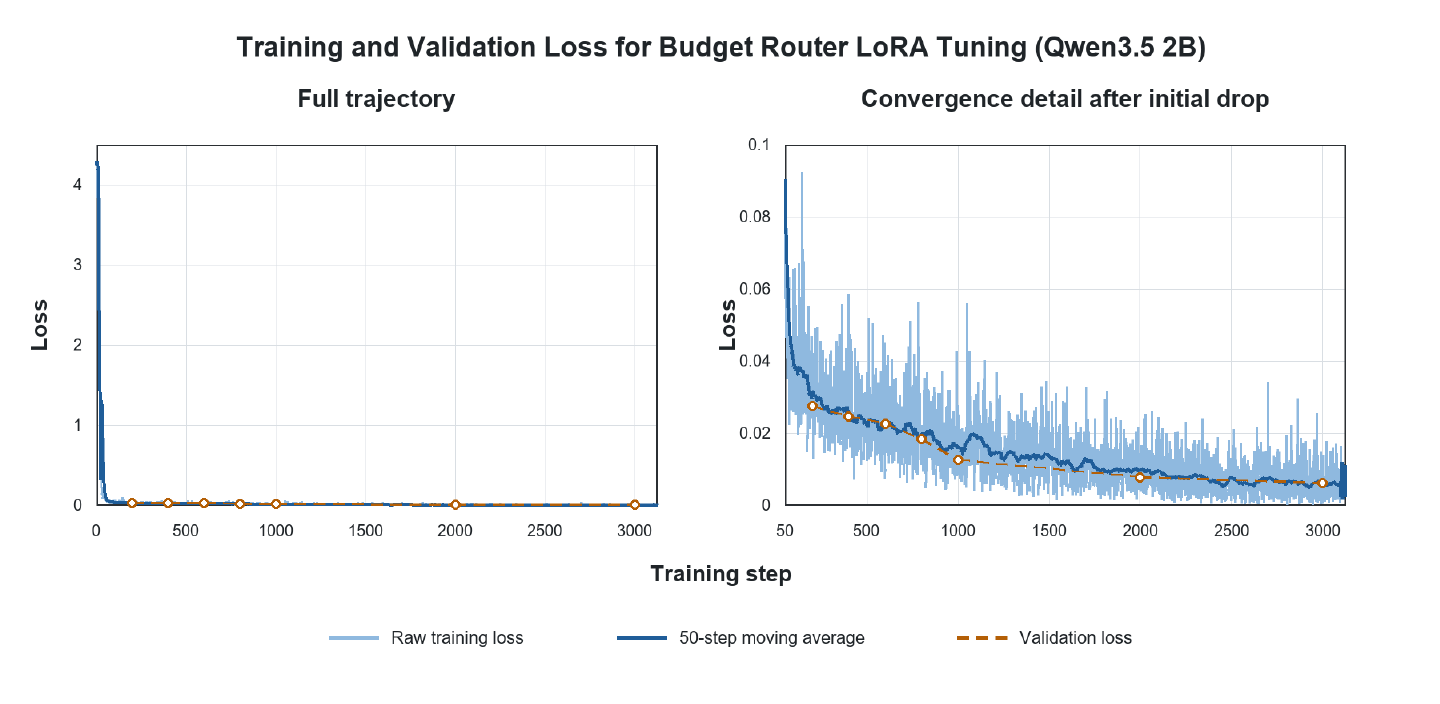}
    \caption{\textbf{Budget Router LoRA training and validation loss.} The left panel shows the full training trajectory. The right panel zooms into the post-drop region to make the convergence trend visible.}
    \label{fig:training-loss}
\end{figure*}

Figure \ref{fig:interface} summarizes the deployment surfaces of 0xClaw. Figure \ref{fig:training-loss} reports the training dynamics of the Budget Router LoRA tuning stage. The loss decreases sharply at the beginning of training and then enters a slower convergence regime. To avoid the initial drop obscuring later-stage behavior, we additionally provide a zoomed-in view after the early rapid descent, where both the smoothed training loss and validation loss continue to decrease and stabilize.

\begin{table*}[t]
\centering
\renewcommand{\arraystretch}{1.2}
\small
\setlength{\tabcolsep}{4pt}
\resizebox{\linewidth}{!}{
\begin{tabular}{llcccccccc}
\toprule
Model & Prompting & Parse & Exact & Token & Time & Think & Repair & Token MAE & Average \\
\midrule
OpenAI GPT-5.4-mini & naive zero-shot & 0.0000 & 0.0000 & 0.0000 & 0.0000 & 0.0000 & 0.0000 & 0.0000 & 0.0000 \\
OpenAI GPT-5.4-mini & schema zero-shot & 1.0000 & 0.0145 & 0.1474 & 0.5642 & 0.5575 & 0.6822 & 1.3617 & 0.3932 \\
OpenAI GPT-5.4-mini & few-shot & 0.9404 & 0.0763 & 0.4461 & 0.3744 & 0.6786 & 0.5990 & 0.5876 & 0.4349 \\
DeepSeek V4 Flash & naive zero-shot & 0.0000 & 0.0000 & 0.0000 & 0.0000 & 0.0000 & 0.0000 & 0.0000 & 0.0000 \\
DeepSeek V4 Flash & schema zero-shot & 1.0000 & 0.0026 & 0.2678 & 0.6665 & 0.2269 & 0.4957 & 0.9669 & 0.3319 \\
DeepSeek V4 Flash & few-shot & 0.9906 & 0.2375 & 0.4797 & 0.5747 & 0.6821 & 0.7481 & 0.5288 & 0.5444 \\
Z.ai GLM-5.1 & naive zero-shot & 0.0000 & 0.0000 & 0.0000 & 0.0000 & 0.0000 & 0.0000 & 0.0000 & 0.0000 \\
Z.ai GLM-5.1 & few-shot & 0.9656 & 0.1155 & 0.4201 & 0.3344 & 0.6781 & 0.7049 & 0.6444 & 0.4506 \\
Qwen3.5-2B raw & naive zero-shot & 0.0000 & 0.0000 & 0.0000 & 0.0000 & 0.0000 & 0.0000 & 0.0000 & 0.0000 \\
Qwen3.5-2B raw & schema zero-shot & 0.9931 & 0.0029 & 0.0640 & 0.7066 & 0.2490 & 0.6922 & 1.7503 & 0.3429 \\
Qwen3.5-2B raw & few-shot & 1.0000 & 0.3486 & 0.4393 & 0.7620 & 0.6844 & 0.6927 & 0.5607 & 0.5854 \\
\bottomrule
\end{tabular}
}
\caption{\textbf{Cross-model prompting baselines for Budget Router.} Values are on the original 0--1 scale.}
\label{tab:budgetrouter_prompt_appendix}
\end{table*}

\begin{table*}[t]
\centering
\renewcommand{\arraystretch}{1.2}
\small
\setlength{\tabcolsep}{4pt}
\resizebox{\linewidth}{!}{
\begin{tabular}{lcccccccccc}
\toprule
Agent & Complete$\uparrow$ & Gate$\uparrow$ & Quality$\uparrow$ & Avg.\ Tokens$\downarrow$ & LLoC & Novelty$\uparrow$ & Usefulness$\uparrow$ & Align$\uparrow$ & Distance$\uparrow$ & pass@1$\uparrow$ \\
\midrule
OpenClaw & \textbf{20/20} & \textbf{20/20} & 80.8 & 1.68M & 757.9 & 56.4 & 82.8 & 79.1 & 97.0 & \textbf{1.00} \\
OpenHands & \textbf{20/20} & \textbf{20/20} & 81.3 & 2.19M & 827.5 & 57.5 & 82.9 & 79.1 & 96.4 & \textbf{1.00} \\
OpenHands-Versa & 18/20 & 18/20 & 78.7 & 2.24M & 632.2 & 56.0 & 80.6 & 78.0 & 97.2 & 0.90 \\
AI-Researcher & 17/20 & 15/20 & 74.6 & 1.15M & 1478.6 & 49.2 & 76.2 & 73.6 & \textbf{97.9} & 0.75 \\
ARIS & \textbf{20/20} & \textbf{20/20} & 84.8 & 4.32M & 1604.7 & 57.3 & 86.2 & 80.3 & 97.1 & \textbf{1.00} \\
Hermes-agent & \underline{19/20} & 18/20 & 82.6 & 3.91M & 1244.7 & 54.8 & 84.2 & 79.8 & 96.5 & 0.90 \\
OpenCode & \textbf{20/20} & \underline{19/20} & 78.0 & \textbf{0.89M} & 442.5 & 48.4 & 80.0 & 76.9 & \underline{97.6} & \underline{0.95} \\
Copilot CLI & \textbf{20/20} & \underline{19/20} & 81.8 & \underline{1.04M} & 638.0 & 51.6 & 84.1 & 79.7 & 96.9 & \underline{0.95} \\
Claude Code & \textbf{20/20} & \underline{19/20} & \textbf{85.7} & 9.17M & 1643.2 & 57.6 & \textbf{87.4} & \textbf{81.2} & 97.1 & \underline{0.95} \\
Codex & \textbf{20/20} & 14/20 & 74.7 & 5.00M & 651.1 & 44.4 & 77.5 & 76.0 & 96.7 & 0.70 \\
\midrule
0xClaw-Native & \textbf{20/20} & \textbf{20/20} & 84.3 & 4.13M & 1245.5 & 57.6 & 86.3 & 80.4 & 95.8 & \textbf{1.00} \\
0xClaw-DF-only & \textbf{20/20} & \textbf{20/20} & 84.2 & 3.25M & 1400.5 & 56.6 & 86.6 & 79.2 & 95.0 & \textbf{1.00} \\
0xClaw-BR-only & \textbf{20/20} & \textbf{20/20} & \underline{85.6} & 3.82M & 1380.0 & \textbf{59.7} & \textbf{87.4} & \underline{80.6} & 95.4 & \textbf{1.00} \\
\rowcolor{lightyellow}
\textbf{0xClaw-BR+DF} ({\textbf{\color{red}Ours}})
& \textbf{20/20}
& \textbf{20/20}
& 84.8{\large\textcolor{red}{$_{+0.0}$}}
& \save{3.72M}{14}
& 1365.9
& \underline{57.8}{\large\textcolor{red}{$_{+0.5}$}}
& \underline{86.7}{\large\textcolor{red}{$_{+0.5}$}}
& 79.5
& 96.7
& \textbf{1.00}{\large\textcolor{red}{$_{+0.00}$}} \\
\bottomrule
\end{tabular}
}
\caption{\textbf{Hackathon benchmark with a second LLM judge.} Agent results across 20 tasks evaluated by GPT-5.5. Red subscripts on the final row mark gains over ARIS, the second-strongest baseline, in absolute units except Avg.\ Tokens, which is a relative reduction. BR and DF denote Budget Router and Deadline Framer. Runtime metrics are in Appendix Table \ref{tab:runtime_appendix}; ablations in Table \ref{tab:ablation_budget_deadline}.}
\label{tab:hackathon_main_openai_judge}
\end{table*}

\begin{table*}[t]
\centering
\renewcommand{\arraystretch}{1.2}
\small
\setlength{\tabcolsep}{4pt}
\resizebox{\linewidth}{!}{
\begin{tabular}{lcccccc}
\toprule
Agent & Avg. Time(s) & Agent Phase(s) & Outer Overhead(s) & Outer Overhead Rate & Est. Router Load(s) & Est. Router Decide(s) \\
\midrule
OpenClaw & 336.3 & -- & -- & -- & -- & -- \\
OpenHands & 518.4 & -- & -- & -- & -- & -- \\
OpenHands-Versa & 517.3 & -- & -- & -- & -- & -- \\
AI-Researcher & 307.6 & -- & -- & -- & -- & -- \\
ARIS & 458.1 & -- & -- & -- & -- & -- \\
Hermes-agent & 529.0 & -- & -- & -- & -- & -- \\
\midrule
0xClaw-Native & 644.8 & 630.0 & 14.8 & 2.6\% & -- & -- \\
0xClaw-DF-only & 616.8 & 604.1 & 12.8 & 2.2\% & -- & -- \\
0xClaw-BR-only & 1059.3 & 606.3 & 453.0 & 43.7\% & 32.4 & 291.1 \\
0xClaw-BR+DF & 1179.9 & 776.0 & 403.9 & 35.4\% & 32.4 & 291.1 \\
\bottomrule
\end{tabular}
}
\caption{\textbf{Runtime diagnostics.} Wall-clock time is reported separately because it is affected by network, region, machine state, and local process overhead. Budget Router load and decision times come from a separate local calibration. The overhead rate is averaged over runs, so it does not equal the ratio of the reported column means.}
\label{tab:runtime_appendix}
\end{table*}

Table \ref{tab:runtime_appendix} reports per-agent wall-clock time. Wall-clock is not used as the main sorting criterion because it is affected by network, region, service provider, local machine state, Docker and subprocess overhead, and API rate limiting. For the 0xClaw series, we additionally extract the agent's actual execution-phase time and the outer scheduling overhead. For the Budget Router, the local Qwen3.5-2B load and decision times come from a separate calibration run and represent the additional cost of local deployment rather than API model call time.

\begin{table}[H]
\centering
\renewcommand{\arraystretch}{1.2}
\scriptsize
\setlength{\tabcolsep}{6pt}
\begin{tabular}{lccc}
\toprule
Setting
& \shortstack{Direct weak\\labels}
& \shortstack{Unlabeled\\pseudo-labels}
& \shortstack{Joint Exact\\Match$\uparrow$} \\
\midrule
Matched Weak-SFT
& 10{,}000
& 0
& \underline{22.11\%} \\
Weak-SFT-guided UST
& 5{,}000
& 5{,}000
& \textbf{29.49\%} \\
\bottomrule
\end{tabular}
\caption{\textbf{Weak-supervision comparison.} Joint exact-match performance of matched Weak-SFT and Weak-SFT-guided uncertainty-aware self-training (UST).}
\label{tab:weak_sft_ust}
\end{table}

To test whether the router can improve beyond direct weak labels, we run a controlled comparison between matched weakly supervised SFT and weak-SFT-guided uncertainty-aware self-training (UST) on a subset of the full dataset (Table \ref{tab:weak_sft_ust}). The Weak-SFT baseline uses 10{,}000 direct weak labels; UST replaces half of them with 5{,}000 high-confidence pseudo-labels derived from unlabeled item trajectories. Under an identical training budget, UST raises the Joint Budget Decision Exact Match score from 22.11\% to 29.49\%. The Budget Router need not rely solely on directly aggregated HackRep labels but can further refine its budgeting strategy through self-training on unlabeled item trajectories.

\subsection{Qualitative Examples}
\label{subsec:qualitative}

\begin{figure*}[t]
    \centering
    \includegraphics[width=\linewidth]{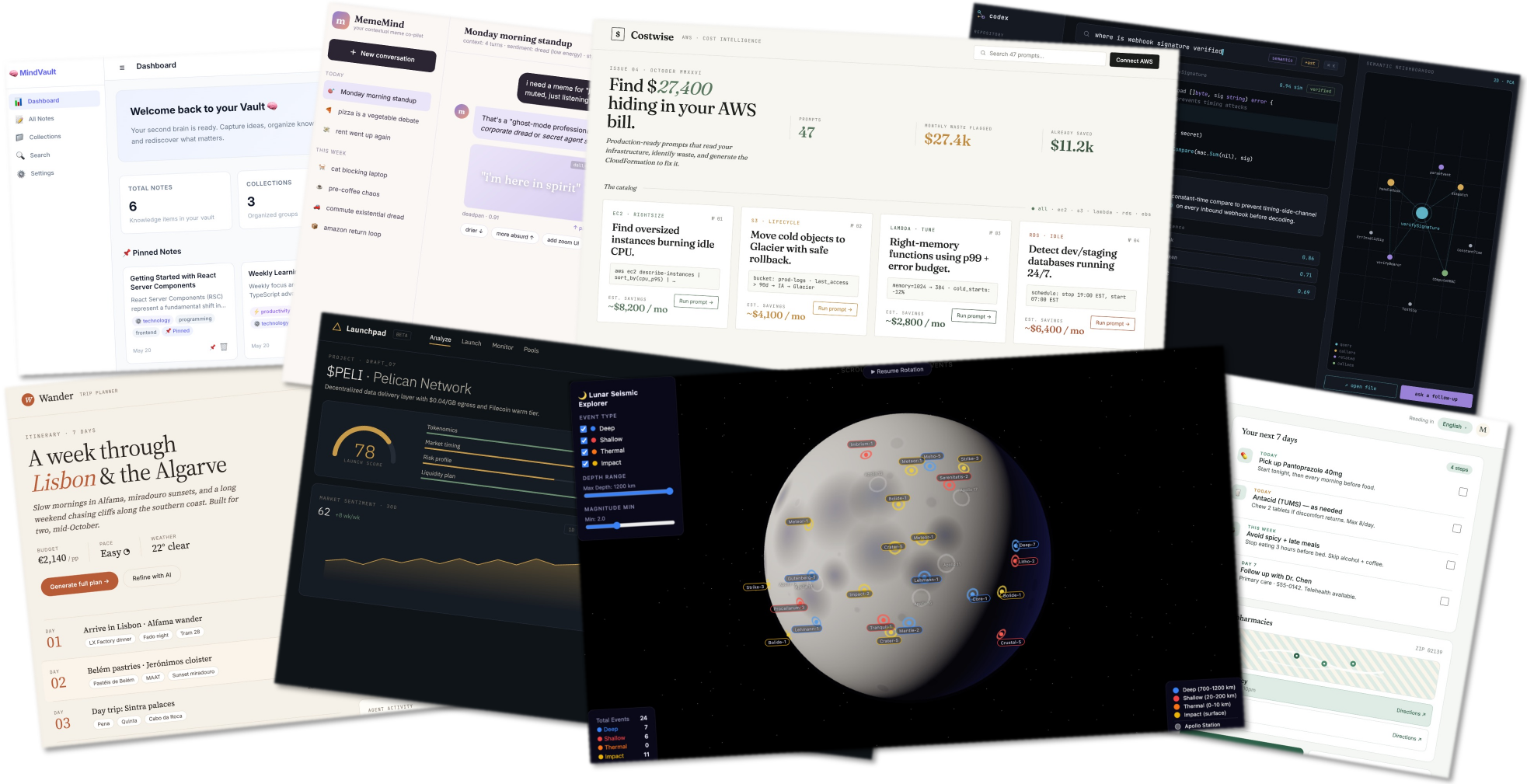}
    \caption{\textbf{Project front-end gallery.} A montage of front-ends from projects produced by 0xClaw across the 20 hackathon tasks, covering note-taking, cloud-cost analysis, code search, trip planning, a token launchpad, and lunar seismic visualization.}
    \label{fig:project_gallery}
\end{figure*}

\begin{figure*}[t]
    \centering
    \includegraphics[width=\linewidth]{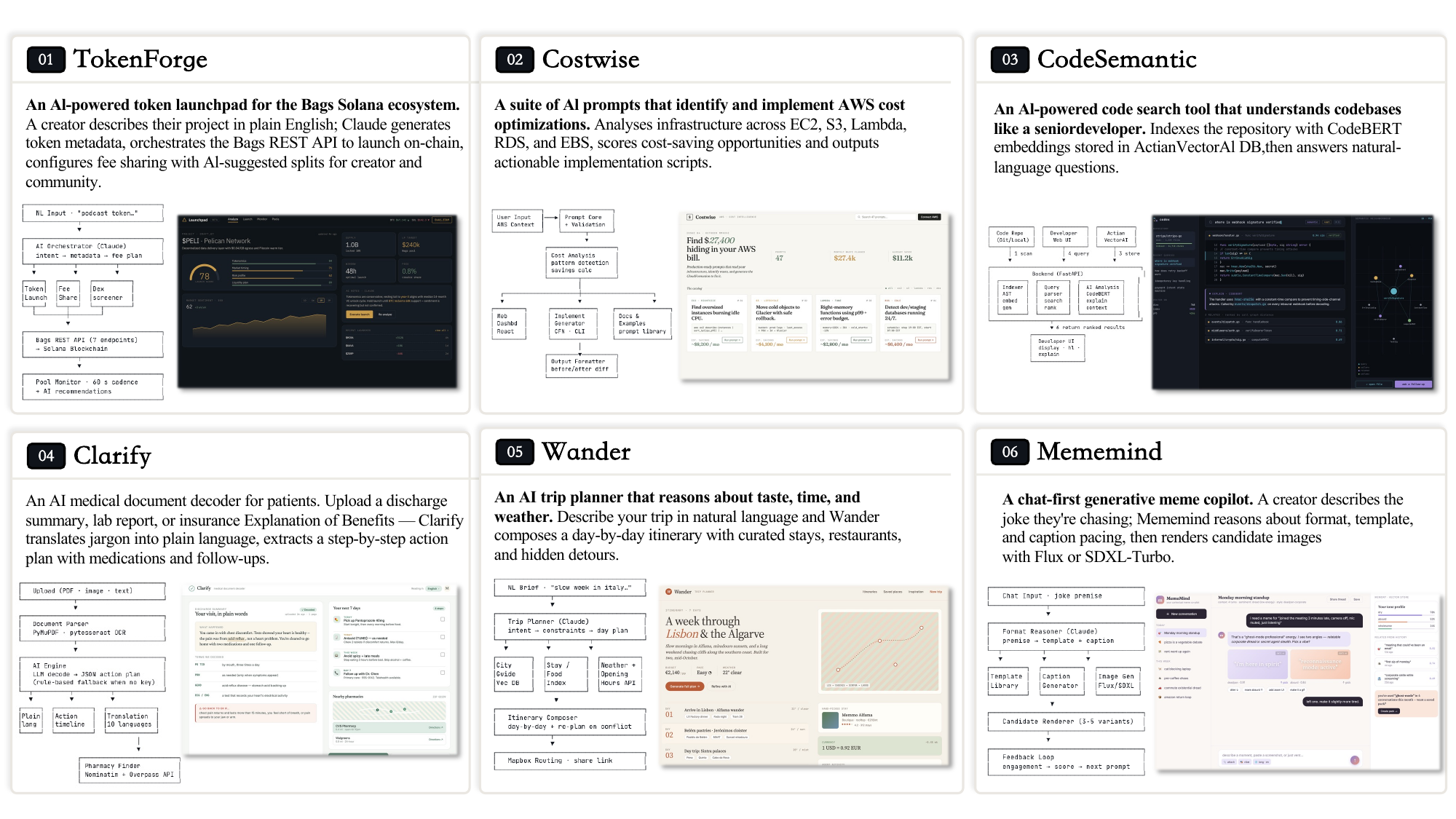}
    \caption{\textbf{Representative \textcolor{LakersPurple}{0\kern-0.2em}
    \textcolor{LakersGold}{x\kern-0.2em}
    \textcolor{LakersPurple}{C\kern-0.2em}
    \textcolor{LakersPurple}{l\kern-0.2em}
    \textcolor{LakersGold}{a\kern-0.2em}
    \textcolor{LakersPurple}{w} projects.} Six end-to-end projects spanning a Solana token launchpad, AWS cost optimization, semantic code search, medical document decoding, trip planning, and meme generation. Each panel shows the project brief, the agent's design pipeline, and the resulting interface.}
    \label{fig:project_details}
\end{figure*}

Figures \ref{fig:project_gallery} and \ref{fig:project_details} show qualitative examples of the projects 0xClaw produced across the 20 hackathon tasks. Figure \ref{fig:project_gallery} is a montage of front-ends that illustrates the range of domains and interface styles. Figure \ref{fig:project_details} zooms into six representative projects and pairs each project brief with the agent's design pipeline and the resulting interface.

%% file: ref.bib
@String(AAAI = {AAAI})

@misc{lu2024aiscientistfullyautomated,
      title={The AI Scientist: Towards Fully Automated Open-Ended Scientific Discovery}, 
      author={Chris Lu and Cong Lu and Robert Tjarko Lange and Jakob Foerster and Jeff Clune and David Ha},
      year={2024},
      eprint={2408.06292},
      archivePrefix={arXiv},
      primaryClass={cs.AI},
      url={https://arxiv.org/abs/2408.06292}, 
}

@misc{yamada2025aiscientistv2workshoplevelautomated,
      title={The AI Scientist-v2: Workshop-Level Automated Scientific Discovery via Agentic Tree Search}, 
      author={Yutaro Yamada and Robert Tjarko Lange and Cong Lu and Shengran Hu and Chris Lu and Jakob Foerster and Jeff Clune and David Ha},
      year={2025},
      eprint={2504.08066},
      archivePrefix={arXiv},
      primaryClass={cs.AI},
      url={https://arxiv.org/abs/2504.08066}, 
}

@misc{jiang2025aideaidrivenexplorationspace,
      title={AIDE: AI-Driven Exploration in the Space of Code}, 
      author={Zhengyao Jiang and Dominik Schmidt and Dhruv Srikanth and Dixing Xu and Ian Kaplan and Deniss Jacenko and Yuxiang Wu},
      year={2025},
      eprint={2502.13138},
      archivePrefix={arXiv},
      primaryClass={cs.AI},
      url={https://arxiv.org/abs/2502.13138}, 
}

@inproceedings{NEURIPS2024_5a7c9475,
 author = {Yang, John and Jimenez, Carlos and Wettig, Alexander and Lieret, Kilian and Yao, Shunyu and Narasimhan, Karthik and Press, Ofir},
 booktitle = {Advances in Neural Information Processing Systems},
 doi = {10.52202/079017-1601},
 editor = {A. Globerson and L. Mackey and D. Belgrave and A. Fan and U. Paquet and J. Tomczak and C. Zhang},
 pages = {50528--50652},
 publisher = {Curran Associates, Inc.},
 title = {SWE-agent: Agent-Computer Interfaces Enable Automated Software Engineering},
 url = {https://proceedings.neurips.cc/paper_files/paper/2024/file/5a7c947568c1b1328ccc5230172e1e7c-Paper-Conference.pdf},
 volume = {37},
 year = {2024}
}

@misc{li2026escapingcontextbottleneckactive,
      title={Escaping the Context Bottleneck: Active Context Curation for LLM Agents via Reinforcement Learning}, 
      author={Xiaozhe Li and Tianyi Lyu and Yizhao Yang and Liang Shan and Siyi Yang and Ligao Zhang and Zhuoyi Huang and Qingwen Liu and Yang Li},
      year={2026},
      eprint={2604.11462},
      archivePrefix={arXiv},
      primaryClass={cs.AI},
      url={https://arxiv.org/abs/2604.11462}, 
}

@inproceedings{baek-etal-2025-researchagent,
    title = "{R}esearch{A}gent: Iterative Research Idea Generation over Scientific Literature with Large Language Models",
    author = "Baek, Jinheon  and
      Jauhar, Sujay Kumar  and
      Cucerzan, Silviu  and
      Hwang, Sung Ju",
    editor = "Chiruzzo, Luis  and
      Ritter, Alan  and
      Wang, Lu",
    booktitle = "Proceedings of the 2025 Conference of the Nations of the Americas Chapter of the Association for Computational Linguistics: Human Language Technologies (Volume 1: Long Papers)",
    month = apr,
    year = "2025",
    address = "Albuquerque, New Mexico",
    publisher = "Association for Computational Linguistics",
    url = "https://aclanthology.org/2025.naacl-long.342/",
    doi = "10.18653/v1/2025.naacl-long.342",
    pages = "6709--6738",
    ISBN = "979-8-89176-189-6"
}

@misc{zhang2025aflowautomatingagenticworkflow,
      title={AFlow: Automating Agentic Workflow Generation}, 
      author={Jiayi Zhang and Jinyu Xiang and Zhaoyang Yu and Fengwei Teng and Xionghui Chen and Jiaqi Chen and Mingchen Zhuge and Xin Cheng and Sirui Hong and Jinlin Wang and Bingnan Zheng and Bang Liu and Yuyu Luo and Chenglin Wu},
      year={2025},
      eprint={2410.10762},
      archivePrefix={arXiv},
      primaryClass={cs.AI},
      url={https://arxiv.org/abs/2410.10762}, 
}

@misc{zhang2025multiagentarchitecturesearchagentic,
      title={Multi-agent Architecture Search via Agentic Supernet}, 
      author={Guibin Zhang and Luyang Niu and Junfeng Fang and Kun Wang and Lei Bai and Xiang Wang},
      year={2025},
      eprint={2502.04180},
      archivePrefix={arXiv},
      primaryClass={cs.LG},
      url={https://arxiv.org/abs/2502.04180}, 
}

@inproceedings{yue-etal-2025-masrouter,
    title = "{M}as{R}outer: Learning to Route {LLM}s for Multi-Agent Systems",
    author = "Yue, Yanwei  and
      Zhang, Guibin  and
      Liu, Boyang  and
      Wan, Guancheng  and
      Wang, Kun  and
      Cheng, Dawei  and
      Qi, Yiyan",
    editor = "Che, Wanxiang  and
      Nabende, Joyce  and
      Shutova, Ekaterina  and
      Pilehvar, Mohammad Taher",
    booktitle = "Proceedings of the 63rd Annual Meeting of the Association for Computational Linguistics (Volume 1: Long Papers)",
    month = jul,
    year = "2025",
    address = "Vienna, Austria",
    publisher = "Association for Computational Linguistics",
    url = "https://aclanthology.org/2025.acl-long.757/",
    doi = "10.18653/v1/2025.acl-long.757",
    pages = "15549--15572",
    ISBN = "979-8-89176-251-0"
}

@inproceedings{han-etal-2025-token,
    title = "Token-Budget-Aware {LLM} Reasoning",
    author = "Han, Tingxu  and
      Wang, Zhenting  and
      Fang, Chunrong  and
      Zhao, Shiyu  and
      Ma, Shiqing  and
      Chen, Zhenyu",
    editor = "Che, Wanxiang  and
      Nabende, Joyce  and
      Shutova, Ekaterina  and
      Pilehvar, Mohammad Taher",
    booktitle = "Findings of the Association for Computational Linguistics: ACL 2025",
    month = jul,
    year = "2025",
    address = "Vienna, Austria",
    publisher = "Association for Computational Linguistics",
    url = "https://aclanthology.org/2025.findings-acl.1274/",
    doi = "10.18653/v1/2025.findings-acl.1274",
    pages = "24842--24855",
    ISBN = "979-8-89176-256-5"
}

@misc{li2026selfbudgeteradaptivetokenallocation,
      title={SelfBudgeter: Adaptive Token Allocation for Efficient LLM Reasoning}, 
      author={Zheng Li and Qingxiu Dong and Jingyuan Ma and Di Zhang and Kai Jia and Zhifang Sui},
      year={2025},
      eprint={2505.11274},
      archivePrefix={arXiv},
      primaryClass={cs.AI},
      url={https://arxiv.org/abs/2505.11274}, 
}

@misc{liu2025budgetawaretooluseenableseffective,
      title={Budget-Aware Tool Use Enables Effective Agent Scaling}, 
      author={Tengxiao Liu and Zifeng Wang and Jin Miao and I-Hung Hsu and Jun Yan and Jiefeng Chen and Rujun Han and Fangyuan Xu and Yanfei Chen and Ke Jiang and Samira Daruki and Yi Liang and William Yang Wang and Tomas Pfister and Chen-Yu Lee},
      year={2025},
      eprint={2511.17006},
      archivePrefix={arXiv},
      primaryClass={cs.AI},
      url={https://arxiv.org/abs/2511.17006}, 
}

@inproceedings{10.1609/aaai.v39i1.32053,
author = {Shen, Guobin and Zhao, Dongcheng and Bao, Aorigele and He, Xiang and Dong, Yiting and Zeng, Yi},
title = {StressPrompt: does stress impact large language models and human performance similarly?},
year = {2025},
isbn = {978-1-57735-897-8},
publisher = {AAAI Press},
url = {https://doi.org/10.1609/aaai.v39i1.32053},
doi = {10.1609/aaai.v39i1.32053},
booktitle = {Proceedings of the Thirty-Ninth AAAI Conference on Artificial Intelligence and Thirty-Seventh Conference on Innovative Applications of Artificial Intelligence and Fifteenth Symposium on Educational Advances in Artificial Intelligence},
articleno = {80},
numpages = {9},
series = {AAAI'25/IAAI'25/EAAI'25}
}

@misc{sehgal2026realtimedeadlinesrevealtemporal,
      title={Real-Time Deadlines Reveal Temporal Awareness Failures in LLM Strategic Dialogues}, 
      author={Neil K. R. Sehgal and Sharath Chandra Guntuku and Lyle Ungar},
      year={2026},
      eprint={2601.13206},
      archivePrefix={arXiv},
      primaryClass={cs.AI},
      url={https://arxiv.org/abs/2601.13206}, 
}

@misc{wang2026timebudgetconstraintdrivenonline,
      title={On Time, Within Budget: Constraint-Driven Online Resource Allocation for Agentic Workflows}, 
      author={Xinglin Wang and Zishen Liu and Shaoxiong Feng and Peiwen Yuan and Yiwei Li and Jiayi Shi and Yueqi Zhang and Chuyi Tan and Ji Zhang and Boyuan Pan and Yao Hu and Kan Li},
      year={2026},
      eprint={2605.06110},
      archivePrefix={arXiv},
      primaryClass={cs.AI},
      url={https://arxiv.org/abs/2605.06110}, 
}

@article{halmans2026hackrep,
  title={HackRep: A Large-Scale Dataset of GitHub Hackathon Projects},
  author={Halmans, Sjoerd and Paganini, Lavinia and Serebrenik, Alexander and Nolte, Alexander},
  journal={arXiv preprint arXiv:2603.29672},
  year={2026}
}

@inproceedings{hu2022lora,
  title={Lo{RA}: Low-Rank Adaptation of Large Language Models},
  author={Hu, Edward J. and Shen, Yelong and Wallis, Phillip and Allen-Zhu, Zeyuan and Li, Yuanzhi and Wang, Shean and Wang, Lu and Chen, Weizhu},
  booktitle={International Conference on Learning Representations},
  year={2022}
}

@inproceedings{wang2025openhands,
  title={{OpenHands}: An Open Platform for {AI} Software Developers as Generalist Agents},
  author={Wang, Xingyao and Li, Boxuan and Song, Yufan and Xu, Frank F and Tang, Xiangru and Zhuge, Mingchen and Pan, Jiayi and Song, Yueqi and Li, Bowen and Singh, Jaskirat and others},
  booktitle={International Conference on Learning Representations},
  volume={2025},
  pages={65882--65919},
  year={2025}
}

@inproceedings{soni2026coding,
  title={Coding agents with multimodal browsing are generalist problem solvers},
  author={Soni, Aditya Bharat and Li, Boxuan and Wang, Xingyao and Chen, Valerie and Neubig, Graham},
  booktitle={Findings of the Association for Computational Linguistics: EACL 2026},
  pages={6052--6069},
  year={2026}
}

@article{tang2026ai,
  title={{AI-Researcher}: Autonomous Scientific Innovation},
  author={Tang, Jiabin and Xia, Lianghao and Li, Zhonghang and Huang, Chao},
  journal={Advances in Neural Information Processing Systems},
  volume={38},
  pages={9481--9520},
  year={2026}
}

@article{yang2026aris,
  title={ARIS: Autonomous Research via Adversarial Multi-Agent Collaboration},
  author={Yang, Ruofeng and Li, Yongcan and Li, Shuai},
  journal={arXiv preprint arXiv:2605.03042},
  year={2026}
}

@misc{openclaw2026,
  title        = {OpenClaw: Personal AI Assistant},
  author       = {{OpenClaw Contributors}},
  year         = {2026},
  url          = {https://github.com/openclaw/openclaw},
  note         = {Open-source software. Accessed: 2026-05-25}
}

@misc{hermesagent2026,
  title        = {Hermes Agent},
  author       = {{Nous Research}},
  year         = {2026},
  url          = {https://github.com/NousResearch/hermes-agent},
  note         = {Open-source software. Accessed: 2026-05-25}
}

@article{zheng2023judging,
  title={Judging {LLM}-as-a-Judge with {MT-Bench} and Chatbot Arena},
  author={Zheng, Lianmin and Chiang, Wei-Lin and Sheng, Ying and Zhuang, Siyuan and Wu, Zhanghao and Zhuang, Yonghao and Lin, Zi and Li, Zhuohan and Li, Dacheng and Xing, Eric and others},
  journal={Advances in neural information processing systems},
  volume={36},
  pages={46595--46623},
  year={2023}
}

@article{zhang2026mlrc,
  title={MLRC-Bench: Can Language Agents Solve Machine Learning Research Challenges?},
  author={Zhang, Yunxiang and Khalifa, Muhammad and Bhushan, Shitanshu and Murphy, Grant and Logeswaran, Lajanugen and Kim, Jaekyeom and Lee, Moontae and Lee, Honglak and Wang, Lu},
  journal={Advances in Neural Information Processing Systems},
  volume={38},
  year={2026}
}

@inproceedings{falk2025hackathons,
  title={How Do Hackathons Foster Creativity? Towards Automated Evaluation of Creativity at Scale},
  author={Falk, Jeanette and Chen, Yiyi and Rafner, Janet and Zhang, Mike and Bjerva, Johannes and Nolte, Alexander},
  booktitle={Proceedings of the 2025 CHI Conference on Human Factors in Computing Systems},
  pages={1--23},
  year={2025},
  publisher={Association for Computing Machinery},
  doi={10.1145/3706598.3713447},
  url={https://doi.org/10.1145/3706598.3713447}
}

@article{chen2021evaluating,
  title={Evaluating large language models trained on code},
  author={Chen, Mark and Tworek, Jerry and Jun, Heewoo and Yuan, Qiming and Pinto, Henrique Ponde De Oliveira and Kaplan, Jared and Edwards, Harri and Burda, Yuri and Joseph, Nicholas and Brockman, Greg and others},
  journal={arXiv preprint arXiv:2107.03374},
  year={2021}
}

@inproceedings{si2025can,
  title={Can llms generate novel research ideas? a large-scale human study with 100+ nlp researchers},
  author={Si, Chenglei and Yang, Diyi and Hashimoto, Tatsunori},
  booktitle={International Conference on Learning Representations},
  volume={2025},
  pages={94003--94092},
  year={2025}
}

@article{qiu2025ai,
  title={{AI Idea Bench 2025}: {AI} Research Idea Generation Benchmark},
  author={Qiu, Yansheng and Zhang, Haoquan and Xu, Zhaopan and Li, Ming and Song, Diping and Wang, Zheng and Zhang, Kaipeng},
  journal={arXiv preprint arXiv:2504.14191},
  year={2025}
}

@inproceedings{reimers2019sentence,
  title={Sentence-{BERT}: Sentence Embeddings using Siamese {BERT}-Networks},
  author={Reimers, Nils and Gurevych, Iryna},
  booktitle={Proceedings of the 2019 conference on empirical methods in natural language processing and the 9th international joint conference on natural language processing (EMNLP-IJCNLP)},
  pages={3982--3992},
  year={2019}
}

@article{metz2015comparing,
  title={Comparing published multi-label classifier performance measures to the ones obtained by a simple multi-label baseline classifier},
  author={Metz, Jean and Spola{\^o}r, Newton and Cherman, Everton A and Monard, Maria C},
  journal={arXiv preprint arXiv:1503.06952},
  year={2015}
}

@inproceedings{ratner2017snorkel,
  title={Snorkel: Rapid training data creation with weak supervision},
  author={Ratner, Alexander and Bach, Stephen H and Ehrenberg, Henry and Fries, Jason and Wu, Sen and R{\'e}, Christopher},
  booktitle={Proceedings of the VLDB endowment. International conference on very large data bases},
  volume={11},
  pages={269},
  year={2017}
}

@inproceedings{kohavi1995power,
  title={The Power of Decision Tables},
  author={Kohavi, Ron},
  booktitle={Machine Learning: ECML-95},
  pages={174--189},
  year={1995},
  publisher={Springer},
  doi={10.1007/3-540-59286-5_57}
}

@inproceedings{hong2024metagpt,
  title={{MetaGPT}: Meta Programming for Multi-Agent Collaborative Framework},
  author={Hong, Sirui and Zhuge, Mingchen and Chen, Jonathan and Zheng, Xiawu and Cheng, Yuheng and Wang, Jinlin and Zhang, Ceyao and Yau, Steven and Lin, Zijuan and Zhou, Liyang and others},
  booktitle={International Conference on Learning Representations},
  volume={2024},
  pages={23247--23275},
  year={2024}
}

@article{liu2024lost,
  title={Lost in the Middle: How Language Models Use Long Contexts},
  author={Liu, Nelson F and Lin, Kevin and Hewitt, John and Paranjape, Ashwin and Bevilacqua, Michele and Petroni, Fabio and Liang, Percy},
  journal={Transactions of the association for computational linguistics},
  volume={12},
  pages={157--173},
  year={2024}
}

@inproceedings{qian2024chatdev,
  title={{ChatDev}: Communicative Agents for Software Development},
  author={Qian, Chen and Liu, Wei and Liu, Hongzhang and Chen, Nuo and Dang, Yufan and Li, Jiahao and Yang, Cheng and Chen, Weize and Su, Yusheng and Cong, Xin and others},
  booktitle={Proceedings of the 62nd annual meeting of the association for computational linguistics (volume 1: Long papers)},
  pages={15174--15186},
  year={2024}
}

@article{ege2024and,
  title={What, how and when should I prototype? An empirical study of design team prototyping practices at the IDEA challenge hackathon},
  author={Ege, Daniel Nygaard and Goudswaard, Mark and Gopsill, James and Steinert, Martin and Hicks, Ben},
  journal={Design Science},
  volume={10},
  pages={e22},
  year={2024},
  publisher={Cambridge University Press}
}

@misc{nanobot2026,
  title  = {NanoBot: A Lightweight Open-Source AI Agent},
  author = {Ren, Xubin and {HKU Data Intelligence Lab}},
  year   = {2026},
  url    = {https://github.com/HKUDS/nanobot},
  note   = {Open-source software. Accessed: 2026-05-26}
}

@misc{pasichnyk2026yerkesdodson,
  title  = {The {Y}erkes-{D}odson Curve for {AI} Agents: Emergent Cooperation Under Environmental Pressure in Multi-Agent {LLM} Simulations},
  author = {Pasichnyk, Ivan},
  year   = {2026},
  eprint = {2603.07360},
  archivePrefix = {arXiv},
  primaryClass = {cs.AI},
  url    = {https://arxiv.org/abs/2603.07360}
}

@misc{kang2025winfast,
  title  = {Win Fast or Lose Slow: Balancing Speed and Accuracy in Latency-Sensitive Decisions of {LLM}s},
  author = {Kang, Hao and Zhang, Qingru and Cai, Han and Xu, Weiyuan and Krishna, Tushar and Du, Yilun and Weissman, Tsachy},
  year   = {2025},
  eprint = {2505.19481},
  archivePrefix = {arXiv},
  primaryClass = {cs.AI},
  url    = {https://arxiv.org/abs/2505.19481}
}

@misc{xie2026sparkfire,
  title  = {From Spark to Fire: Modeling and Mitigating Error Cascades in {LLM}-Based Multi-Agent Collaboration},
  author = {Xie, Yizhe and Zhu, Congcong and Zhang, Xinyue and Zhu, Tianqing and Ye, Dayong and Qi, Minfeng and Chen, Huajie and Zhou, Wanlei},
  year   = {2026},
  eprint = {2603.04474},
  archivePrefix = {arXiv},
  primaryClass = {cs.AI},
  url    = {https://arxiv.org/abs/2603.04474}
}

@article{simon1955behavioral,
  title   = {A Behavioral Model of Rational Choice},
  author  = {Simon, Herbert A.},
  journal = {The Quarterly Journal of Economics},
  volume  = {69},
  number  = {1},
  pages   = {99--118},
  year    = {1955},
  publisher = {Oxford University Press}
}

@article{wilson1927,
  author  = {Wilson, Edwin B.},
  title   = {Probable Inference, the Law of Succession, and Statistical Inference},
  journal = {Journal of the American Statistical Association},
  volume  = {22},
  number  = {158},
  pages   = {209--212},
  year    = {1927}
}

@article{wilcoxon1945,
  author  = {Wilcoxon, Frank},
  title   = {Individual Comparisons by Ranking Methods},
  journal = {Biometrics Bulletin},
  volume  = {1},
  number  = {6},
  pages   = {80--83},
  year    = {1945}
}

@article{demsar2006,
  author  = {Dem{\v s}ar, Janez},
  title   = {Statistical Comparisons of Classifiers over Multiple Data Sets},
  journal = {Journal of Machine Learning Research},
  volume  = {7},
  number  = {1},
  pages   = {1--30},
  year    = {2006}
}

@misc{wang2023large,
  title         = {Large Language Models are not Fair Evaluators},
  author        = {Wang, Peiyi and Li, Lei and Chen, Liang and Cai, Zefan and Zhu, Dawei and Lin, Binghuai and Cao, Yunbo and Liu, Qi and Liu, Tianyu and Sui, Zhifang},
  year          = {2023},
  eprint        = {2305.17926},
  archivePrefix = {arXiv},
  primaryClass  = {cs.CL},
  url           = {https://arxiv.org/abs/2305.17926}
}

@article{cassano2023can,
  title={Can It Edit? Evaluating the Ability of Large Language Models to Follow Code Editing Instructions},
  author={Cassano, Federico and Li, Luisa and Sethi, Akul and Shinn, Noah and Brennan-Jones, Abby and Ginesin, Jacob and Berman, Edward and Chakhnashvili, George and Lozhkov, Anton and Anderson, Carolyn Jane and others},
  journal={arXiv preprint arXiv:2312.12450},
  year={2023}
}

@inproceedings{jimenez2024swe,
  title={{SWE-bench}: Can Language Models Resolve Real-World {GitHub} Issues?},
  author={Jimenez, Carlos E and Yang, John and Wettig, Alexander and Yao, Shunyu and Pei, Kexin and Press, Ofir and Narasimhan, Karthik},
  booktitle={International Conference on Learning Representations},
  volume={2024},
  pages={54107--54157},
  year={2024}
}

@misc{aider_polyglot_benchmark,
  author       = {{Aider-AI}},
  title        = {Polyglot Benchmark},
  year         = {2024},
  howpublished = {\url{https://github.com/Aider-AI/polyglot-benchmark}},
  note         = {GitHub repository, accessed 22 August 2026}
}

@misc{opencode2026,
  title        = {OpenCode: Open AI Coding Agent},
  author       = {{OpenCode Contributors}},
  year         = {2026},
  url          = {https://opencode.ai},
  note         = {Open-source software. Accessed: 2026-08-28}
}

@misc{copilotcli2026,
  title        = {GitHub Copilot CLI},
  author       = {{GitHub Next}},
  year         = {2026},
  url          = {https://githubnext.com/projects/copilot-cli},
  note         = {Accessed: 2026-08-28}
}

@misc{claudecode2026,
  title        = {Claude Code: Agentic Coding Tool},
  author       = {{Anthropic}},
  year         = {2026},
  url          = {https://www.anthropic.com/claude-code},
  note         = {Accessed: 2026-08-28}
}

@misc{codex2026,
  title        = {Codex: OpenAI Coding Agent},
  author       = {{OpenAI}},
  year         = {2026},
  url          = {https://openai.com/codex},
  note         = {Accessed: 2026-08-28}
}

@misc{song2026conversationalhumanaudiovisualtalking,
      title={Conversational Human Audio-visual Talking Dialogue Generation},
      author={Junhao Song and Lluis Guasch and Xilin He and Zhongyu Yang and Yingfang Yuan and Weicheng Xie and Linlin Shen and Haijun Lin and Shizhe Liu and Wei Pang and Siyang Song},
      year={2026},
      eprint={2607.02799},
      archivePrefix={arXiv},
      primaryClass={cs.CV},
      url={https://arxiv.org/abs/2607.02799},
}

@misc{song2026positionquantumprogramgeneration,
      title={Position: Quantum Program Generation Must Prioritize Validity Over Probabilistic Scaling},
      author={Junhao Song and Yu Zhou and William Knottenbelt and Yudong Cao},
      year={2026},
      eprint={2607.15313},
      archivePrefix={arXiv},
      primaryClass={cs.LG},
      url={https://arxiv.org/abs/2607.15313},
}

@misc{song2026dataverificationfuturequantum,
      title={Data Verification is the Future of Quantum Computing Copilots},
      author={Junhao Song and Ziqian Bi and Xinliang Chia and William Knottenbelt and Yudong Cao},
      year={2026},
      eprint={2602.04072},
      archivePrefix={arXiv},
      primaryClass={quant-ph},
      url={https://arxiv.org/abs/2602.04072},
}

@inproceedings{song2024sais,
  author    = {Song, Junhao and Yuan, Yingfang and Pang, Wei},
  title     = {{SAIS}: A Novel Bio-Inspired Artificial Immune System Based on Symbiotic Paradigm},
  booktitle = {Proceedings of the Genetic and Evolutionary Computation Conference Companion (GECCO '24 Companion)},
  year      = {2024},
  publisher = {Association for Computing Machinery},
  address   = {New York, NY, USA},
  pages     = {2115--2118},
  doi       = {10.1145/3638530.3664188},
  url       = {https://doi.org/10.1145/3638530.3664188}
}
